\documentclass{article}
\newcommand{\cpssArxivVersion}{}

\author{%
Anurup Naskar$^{1}$ \quad Pritthijit Nath$^{2}$ \quad
Paramita Koley$^{3,4,5}$ \quad Niloy Ganguly$^{4}$ \\
$^{1}$Courant Institute of Mathematical Sciences (CIMS), New York University \\
$^{2}$Department of Applied Mathematics and Theoretical Physics, University of Cambridge \\
$^{3}$International Institute of Information Technology, Bhubaneswar \\
$^{4}$Indian Institute of Technology Kharagpur \\
$^{5}$Indian Statistical Institute 
}

\AddToHook{package/iclr2027_conference/after}{\iclrfinalcopy}
\AddToHook{cmd/maketitle/after}{\lhead{Preprint}}

\AddToHook{begindocument/before}{\colorlet{blue}{black}}

\ifdefined\cpssArxivVersion\else
\documentclass{article}
\author{Anonymous authors}
\fi

\usepackage{iclr2027_conference,times}

\usepackage[T1]{fontenc}

\usepackage{amsmath}
\usepackage{amssymb}
\usepackage{amsthm}
\usepackage{booktabs}
\usepackage{graphicx}
\usepackage{microtype}
\usepackage{multirow}
\usepackage{array}
\usepackage{placeins}
\usepackage{float}

\usepackage[hidelinks]{hyperref}
\usepackage{url}
\usepackage{xurl}
\usepackage{xcolor}
\usepackage{soul}

\definecolor{cpssDeepGreen}{HTML}{000000}
\hypersetup{citebordercolor={0 0 0}}

\usepackage{enumitem}

\title{Conditional Projective Scenario Systems for Long-Horizon Joint Forecasting}

\begin{document}
\maketitle

% Local main-text float spacing; retain +2 mm between table captions and tables.
\newcommand{\cpssFloatTopGap}{\vspace{-1mm}}
\newcommand{\cpssFigureCaptionGap}{\vspace{-3mm}}
\newcommand{\cpssFloatBottomGap}{\vspace{-2mm}}

\vspace{-5mm}
\begin{abstract}
Modern time-series foundation models (TSFMs) can estimate value distributions at individual future time steps, but these marginals do not specify which values are likely to occur together. This matters for quantities such as the future maximum, maximum one-step change, or time spent above a threshold, which depend on the complete forecast trajectory. In this study, we introduce the Conditional Projective Scenario System (CPSS), which transforms marginal forecasts from a frozen TSFM (TimesFM-2.5) into 64 weighted complete trajectories. CPSS first represents broad future alternatives and then introduces finer variations \textcolor{blue}{while preserving exact shared prefixes within each terminal forecast. When the forecast is truncated, identical prefixes merge and their probabilities are summed.} Across eight datasets, CPSS achieves increasing gains over a closely matched 64-trajectory baseline as the forecast horizon grows. On a separate 12-domain, 128-step benchmark, CPSS reduces complete-trajectory error by $6.80\%$ and error on path-dependent quantities by $16.80\%$. \textcolor{blue}{Additional matched experiments isolate a positive contribution from nested sharing, while exact prefix aggregation reduces scoring memory. Together, these results support CPSS as a compact representation for long-horizon joint and path-dependent forecasting.}

\end{abstract}

% Scoped main-text whitespace; restore template defaults before end matter.
% Keep the explicit +2 mm caption-to-table gaps in every table.
\begingroup
% Use the template's heading spacing without additional negative skips.
\setlength{\parskip}{3.25pt}
\setlength{\abovedisplayskip}{2.5pt plus 1pt minus 1pt}
\setlength{\belowdisplayskip}{2.5pt plus 1pt minus 1pt}
\setlength{\abovedisplayshortskip}{0pt plus 1pt}
\setlength{\belowdisplayshortskip}{2.5pt plus 1pt minus 1pt}
\setlength{\textfloatsep}{12pt plus 2pt minus 2pt}
\setlength{\intextsep}{10pt plus 2pt minus 2pt}
\setlength{\floatsep}{10pt plus 2pt minus 2pt}
% Rebuttal revision targets the official 10-page main-text limit.
%

\section{Introduction}
\label{sec:introduction}

Time-series foundation models (TSFMs)~\citep{woo_unified_2024,ansari_chronos_2025} have substantially improved zero-shot and cross-domain forecasting. When predictive uncertainty is expressed through lead-wise quantiles, these forecasts characterise which values are plausible at each future time without specifying how those values are coupled across the forecast horizon. Two forecasts can therefore have identical timestamp-wise marginals while representing very different temporal behaviour, such as persistence versus reversal. \textcolor{blue}{This distinction matters for decisions based on complete-path quantities such as peak demand and ramp events in power systems, hazardous-weather duration, or cumulative exposure and threshold crossings in financial risk.} Such quantities generally require a joint predictive distribution over future trajectories rather than timestamp-wise marginals alone.

Representing this joint distribution becomes increasingly challenging as the forecast horizon grows. An $H$-step trajectory lies in $\mathbb{R}^{H}$, while practical forecasting systems often require uncertainty to be represented by a compact, finite set of scenarios. Under a fixed scenario budget, each trajectory must account for an increasingly rich set of possible temporal evolutions as $H$ grows. Moreover, uncertainty can emerge at different stages of the forecast where multiple futures may agree initially and diverge only at later lead times. These considerations motivate a compact representation that can progressively introduce new uncertainty as the forecast unfolds.

In this paper, we propose a {Conditional Projective Scenario System} (CPSS), which transforms the marginal forecasts of a frozen TSFM into a weighted distribution over complete future trajectories. CPSS uses TimesFM-2.5~\citep{das_decoder_2024} as a carrier and represents deviations from its forecast through a hierarchy of suffix-supported refinements. \textcolor{blue}{Refinements near the root can modify a large portion of the future, whereas deeper refinements act at progressively later lead times and leave the preceding prefix unchanged.} Related scenarios therefore share the same early trajectory before branching into finer alternatives. The hierarchy also distributes probability mass across these branches, so that when a long-horizon forecast is restricted to a shorter horizon, identical prefixes merge and their descendant probabilities are summed. CPSS thus re-organises a fixed scenario budget from coarse to fine while keeping the underlying TSFM frozen.

Experiments demonstrate that this temporal organisation becomes increasingly beneficial as the forecast horizon grows. Across eight standard time-series datasets, we compare CPSS with GlobalBasis-64 (GB64), a closely matched 64-trajectory control in which each scenario is parametrised independently over the full forecast horizon using the same frozen carrier. CPSS exhibits a clear horizon-dependent crossover, performing worse at short horizons but reaching $+8.52$ energy skill points at $H=720$. \textcolor{blue}{On a separate 96-case, 12-domain evaluation at $H=128$,} CPSS reduces complete-trajectory energy by $6.80\%$ and the continuous ranked probability score (CRPS) of path-dependent quantities by $16.80\%$. Under a shared-carrier comparison, CPSS also reduces complete-path energy relative to TimeMCL~\citep{cortes_winner_2025} while remaining competitive on timestamp-wise forecasting metrics.

Overall, the key contributions of this paper are:
\begin{enumerate}[leftmargin=*,topsep=2pt,itemsep=1pt,parsep=0pt,partopsep=0pt]
    \item \textbf{Hierarchical scenario construction:} We introduce CPSS, a finite weighted distribution over complete future trajectories constructed around a frozen TSFM carrier using hierarchical, suffix-supported refinements.
    
    \item \textcolor{blue}{\textbf{Exact shared-prefix consistency:} Within one terminal forecast, restriction merges descendants that have not diverged and sums their probabilities. This preserves prefix-dependent objectives and enables smaller scoring computations.}
    
    \item \textbf{Long-horizon advantage:} We demonstrate a systematic horizon-dependent crossover relative to the closely matched GB64 control, with the advantage of CPSS increasing as the forecast horizon grows and reaching $+8.52$ energy skill points at $H=720$.
    
    \item \textcolor{blue}{\textbf{Component and forecasting evidence:} A matched local-basis experiment isolates a positive energy contribution from nested sharing. On both the 96-case and 569-case $H=128$ evaluations, CPSS improves the four-functional CRPS composite over GB64 and the TimeMCL adapter.}
\end{enumerate}

\section{Related Work}
\label{sec:related}

\subsection{Foundation models and joint trajectory forecasting}

TSFMs have substantially improved zero-shot and cross-domain forecasting through architectures based on patched decoders, tokenised predictive distributions, masked encoders, and universal forecasting interfaces~\citep{das_decoder_2024,ansari_chronos_2024,woo_unified_2024,ansari_chronos_2025}. More recent models extend these capabilities across forecasting regimes and probabilistic outputs, including TiRex~\citep{podest_tirex_2026} and Moirai-2~\citep{liu_moirai_2026}. When uncertainty is represented through lead-wise quantiles or marginal predictive distributions, these models provide strong information about individual future times, but do not by themselves specify how uncertainty is coupled across the complete forecast trajectory. \textcolor{blue}{CPSS builds on these marginal forecasts by keeping the foundation model frozen and learning a structured joint distribution around them.}

Compared with marginal forecasting, joint trajectory forecasting seeks a distribution over complete future paths. Existing approaches use multiple-choice trajectory sets~\citep{cortes_winner_2025}, weighted finite scenarios~\citep{dai_samples_2026}, copula-based dependence models~\citep{ashok_tactis_2024}, or conditional generative processes~\citep{kollovieh_flow_2025}. CPSS is closest to finite-scenario methods, but organises its support hierarchically, with related trajectories sharing identical prefixes and diverging only through progressively later refinements. This ultimately yields a nested coarse-to-fine representation rather than a collection of independently parameterised paths.

\subsection{Finite scenarios, cross-horizon structure, and probabilistic scoring}

Finite scenario representations have a long history in stochastic programming, where complex or continuous uncertainty distributions are approximated by a smaller weighted set of representative outcomes~\citep{dupacova_scenario_2003}. Related probabilistic work studies consistency between distributions defined at different resolutions or under marginalisation, including consistent recovery of joint distributions and marginalisation-compatible forecasting~\citep{majid_consistent_2025,yalavarthi_marginalization_2026}. Any distribution over complete $H$-step trajectories naturally induces a valid shorter-horizon distribution by truncation. \textcolor{blue}{CPSS imposes an additional support-level structure by ensuring that trajectories on the same branch are identical before they diverge.} Restricting the forecast to an earlier horizon therefore causes such descendants to merge into a single coarse scenario, whose probability is the sum of their descendant masses. \textcolor{blue}{CPSS extends conventional finite-scenario representations through carrier-conditioned suffix refinements that enforce exact shared-prefix identities and mass-preserving coalescence, with measurable predictive and computational benefits.}

Evaluating these forecasts requires distinguishing joint trajectory quality from timestamp-wise accuracy. Proper scoring rules \textcolor{blue}{therefore} provide a principled framework for doing so~\citep{gneiting_strictly_2007}. We use the energy score to evaluate distributions over complete trajectory vectors, while CRPS evaluates both timestamp-wise marginals and scalar functionals of a trajectory. This separation enables us to test whether improved joint structure translates into better prediction of path-dependent quantities without sacrificing the quality of the induced marginal forecasts.

\section{Conditional Projective Scenario System}
\label{sec:method}

\subsection{Carrier-conditioned distribution over complete paths}
\label{sec:carrier}

Given an observed history $x$, the frozen TimesFM-2.5 carrier produces nine quantile trajectories over a forecast horizon of length $H$. Let
$q_{\tau}(x)\in\mathbb{R}^{H}$
denote the trajectory associated with quantile level $\tau$, and let
$q_{\tau,t}(x)$ denote its value at forecast step $t$. We use the median trajectory
\begin{equation}
m(x)=q_{0.5}(x)\in\mathbb{R}^{H}
\end{equation}
as the centre of the forecast. We also summarise the uncertainty provided by the carrier using the mean width of the 10th--90th percentile interval,
\begin{equation}
c(x) = \max\left\{\frac{1}{H}\sum_{t=1}^{H}\left|q_{0.9,t}(x)-q_{0.1,t}(x)\right|,10^{-3}\right\}.
\label{eq:carrier-scale}
\end{equation}
The lower bound of $10^{-3}$ prevents numerical degeneracy when the carrier uncertainty is very small. With this safeguard, $c(x)$ provides a stable, target-independent scale for the scenario head. The learned refinements introduced below determine both the magnitude of the resulting scenario spread and how that spread evolves across the forecast horizon.

CPSS models the joint predictive distribution using a fixed set of $L=64$ complete future trajectories. For history $x$, we write
\begin{equation}
Q_x^{H} = \sum_{\ell=1}^{L} \omega_{\ell}(x)\, 
\delta_{Z_{\ell}(x)},
\qquad
\omega_{\ell}(x)\geq 0,
\qquad
\sum_{\ell=1}^{L}\omega_{\ell}(x)=1.
\label{eq:path-distribution}
\end{equation}
Here, $Z_{\ell}(x)\in\mathbb{R}^{H}$ is the $\ell$-th complete future trajectory and $\omega_{\ell}(x)$ is its probability mass. The notation $\delta_{Z_{\ell}(x)}$ denotes a Dirac point mass concentrated at $Z_{\ell}(x)$. Thus, $Q_x^{H}$ is a normalised discrete distribution over complete future paths. We next describe how the trajectories $Z_{\ell}(x)$ are constructed around the carrier forecast.

\subsection{Suffix-supported hierarchical refinement}
\label{sec:hierarchical-refinement}

Rather than parameterising each of the $L$ trajectories independently over the entire forecast horizon, CPSS organises them as the leaves of a binary tree. Each node introduces a refinement to the trajectory inherited from its parent. Refinements near the root may influence a large portion of the future, while refinements deeper in the tree begin progressively later and modify only the remaining suffix. As a result, related scenarios share an identical prefix before separating into finer alternatives.

Let $\tau_v\in\{0,\ldots,H-1\}$ denote the forecast index after which the refinement associated with node $v$ becomes active. For a temporal basis index $k$, we define a temporal basis function:
\begin{equation}
\phi_{\tau_v,k}(t)
= \mathbf{1}\{t>\tau_v\} \kappa_{\tau_v,k} \cos\left(\frac{\pi k(t-\tau_v-1/2)}{H-\tau_v}\right),
\qquad
t\in\{1,\ldots,H\},
\label{eq:suffix-basis}
\end{equation}
where $\mathbf{1}\{\cdot\}$ is the indicator function and
$\kappa_{\tau_v,k}$ is a fixed scaling constant for the basis component. The indicator makes
$\phi_{\tau_v,k}(t)$ exactly zero for all $t\leq\tau_v$. A refinement introduced at node $v$ therefore cannot alter the prefix that precedes its activation point.

For each node $v$, the scenario head predicts bounded coefficients
$\alpha_{v,k}(x)$ for a fixed collection of temporal basis functions. The refinement contributed by that node is:
\begin{equation}
u_v(x)
=
\sum_{k\in\mathcal{K}}
\alpha_{v,k}(x)\,
\phi_{\tau_v,k},
\label{eq:node-refinement}
\end{equation}
where $\mathcal{K}$ denotes the set of basis indices used by CPSS. In the headline configuration, each refinement level uses four cosine components. Combining several basis components allows the model to represent different temporal patterns, while suffix support ensures that refinements introduced later in the tree leave earlier forecast values unchanged.

A complete trajectory is obtained by following a path from the root to a terminal leaf and accumulating the refinements encountered along that path:
\begin{equation}
Z_{\ell}(x) = m(x) + c(x) \sum_{v\preceq\ell} u_v(x).
\label{eq:leaf-path}
\end{equation}
The relation $v\preceq\ell$ means that node $v$ lies on the root-to-leaf path terminating at leaf $\ell$. The carrier median $m(x)$ therefore provides the common central trajectory, while $c(x)$ scales the learned residual structure. Since every descendant can modify only its designated suffix, two related leaves remain exactly identical until the point at which their corresponding branches become active and diverge.

% \begin{figure}[t]
% \centering
% \includegraphics[width=\linewidth]{figures/v7_method.pdf}
% \caption{CPSS constructs complete future trajectories through progressively later suffix-supported refinements. Related trajectories share an identical prefix until they branch. Restricting the forecast to an earlier horizon therefore allows identical prefixes to merge while their probability masses are summed.}
% \label{fig:method}
% \end{figure}

\textcolor{blue}{The suffix structure and tree hierarchy therefore serve complementary roles. Suffix support determines when additional variation may enter the forecast, while hierarchical branching determines which scenarios share a common earlier trajectory and how a coarse possibility divides into finer alternatives.} Together, these components organise the fixed scenario budget from coarse to fine as the forecast horizon unfolds.

\subsection{Probability masses and exact restriction}
\label{sec:restriction}

\textcolor{blue}{We assign probability mass to the branches of the scenario tree} (\textcolor{black}{Figure~\ref{fig:branching}}). Each internal node $v$ predicts a branch probability $p_v(x)=\sigma\bigl(\eta_v(x)\bigr)$, where $\eta_v(x)\in\mathbb{R}$ is the branch logit predicted by the scenario head and $\sigma(r)=1/(1+\exp(-r))$ is the logistic sigmoid. For terminal leaf $\ell$, let
$b_{\ell v}\in\{0,1\}$ indicate which child of node $v$ is followed along the root-to-leaf path. The probability mass assigned to leaf $\ell$ is then:
\begin{equation}
\omega_{\ell}(x)
=
\prod_{v\prec\ell}
p_v(x)^{b_{\ell v}}
\left[1-p_v(x)\right]^{1-b_{\ell v}},
\label{eq:leaf-mass}
\end{equation}
where $v\prec\ell$ denotes the internal nodes encountered before reaching terminal leaf $\ell$. At every internal node, the incoming probability mass is divided between its two children. Consequently, the masses of all terminal leaves sum to one.

\begin{figure}[t]
\cpssFloatTopGap
\centering
\includegraphics[width=0.90\linewidth,keepaspectratio]{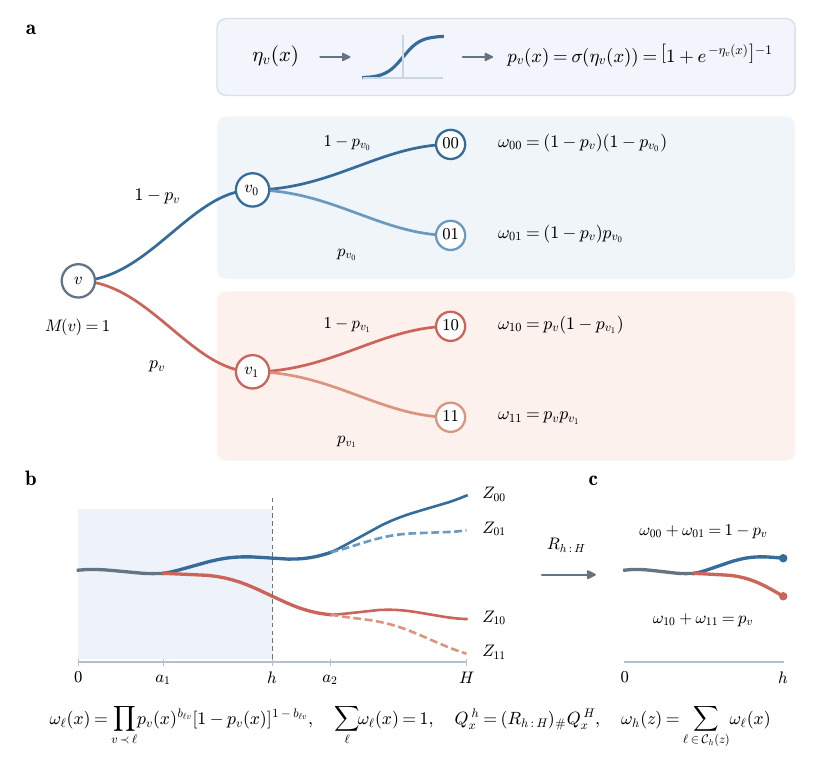}
\cpssFigureCaptionGap
\caption{\textcolor{cpssDeepGreen}{Illustrative sigmoid branching and exact prefix merging mechanism in CPSS using four schematic leaves. (a) Each node converts its history-conditioned logit into $p_v(x)=\sigma(\eta_v(x))$, assigning fractions $1-p_v$ and $p_v$ of its incoming mass to its children. Binary leaf indices identify the branch sequence, and terminal masses multiply the corresponding conditional probabilities, with dependence on $x$ suppressed in the tree. (b) Suffix refinements at $a_1$ and $a_2$ produce nested shared prefixes. Shading marks the prefix \textcolor{blue}{kept} at $a_1<h<a_2$. (c) Restriction merges each pair of identical prefixes and sums its masses. Colours link descendants to their trajectories, and line widths do not encode probabilities.}}
\label{fig:branching}
\cpssFloatBottomGap
\end{figure}

\textcolor{blue}{To examine the predictive distribution at a shorter horizon $h<H$, we define the restriction operator}
\begin{equation}
R_{h:H}:\mathbb{R}^{H}\rightarrow\mathbb{R}^{h},
\qquad
R_{h:H}(z_1,\ldots,z_H)
=
(z_1,\ldots,z_h),
\end{equation}
which retains only the first $h$ forecast steps. \textcolor{blue}{Applying this operator to every trajectory induces the shorter-horizon distribution}
\begin{equation}
Q_x^{h}
=
(R_{h:H})_{\#}Q_x^{H},
\label{eq:projective}
\end{equation}
where $(R_{h:H})_{\#}$ denotes the pushforward of the distribution under the restriction map.

For a generic set of complete trajectories, restricting the horizon simply truncates every path. CPSS provides additional structure because descendants whose later refinements have not yet become active are exactly identical over the first $h$ steps. For a restricted trajectory $z\in\mathbb{R}^{h}$, we define its prefix class as:
\begin{equation}
\mathcal{C}_h(z)
=
\left\{
\ell
:
R_{h:H}Z_{\ell}(x)=z
\right\}.
\label{eq:prefix-class}
\end{equation}
\textcolor{blue}{All terminal leaves in $\mathcal{C}_h(z)$ therefore correspond to the same trajectory at horizon $h$, and their masses can be combined as}
\begin{equation}
\omega_h(z)
=
\sum_{\ell\in\mathcal{C}_h(z)}
\omega_{\ell}(x).
\label{eq:coalesced-mass}
\end{equation}
\textcolor{blue}{Exact consistency is guaranteed across restrictions of a single terminal forecast distribution, providing a coherent family of nested scenarios for multiple planning horizons. The parameterisation enforces the shared-prefix identities, so training optimises predictive quality within this structure. For any action and cost depending only on the forecast prefix, grouping equal prefixes leaves the expected cost and its optimum unchanged. Appendix~\ref{app:prefix-computation} gives the regrouping identity and measured scoring savings.}

\subsection{Training objective}
\label{sec:training-objective}

The predictive distribution in Equation~\ref{eq:path-distribution} is defined over complete trajectories, so a timestamp-wise training loss alone cannot evaluate the dependence structure across forecast steps. We therefore use the energy score as the primary complete-path objective. For a predictive distribution $\mu$ over $\mathbb{R}^{h}$, an observed future
$y\in\mathbb{R}^{h}$, and the scaled Euclidean distance $d_h(u,v) = h^{-1/2}\lVert u-v\rVert_2$, 
the energy score (ES) is defined as:
\begin{equation}
\operatorname{ES}(\mu,y)
=
\int d_h(z,y)\,\mathrm{d}\mu(z)
-
\frac{1}{2}
\iint
d_h(z,z')
\,\mathrm{d}\mu(z)
\,\mathrm{d}\mu(z').
\label{eq:energy}
\end{equation}
\textcolor{blue}{The first term measures the distance between the predicted trajectories and the realised future.} The second term accounts for dispersion within the predictive distribution. Lower ES scores indicate better probabilistic forecasts.

For a finite CPSS distribution, these integrals reduce to weighted sums. Let $ Z_i^{(h)} = R_{h:H}Z_i(x) $ denote the $i$-th trajectory restricted to horizon $h$. \textcolor{blue}{We use the following distance vector and matrix}
\begin{equation}
(\mathbf{d}_y)_i=d_h\bigl(Z_i^{(h)},y\bigr),
\qquad
D_{ij}=d_h\bigl(Z_i^{(h)},Z_j^{(h)}\bigr).
\end{equation}
\textcolor{blue}{Here,} $\mathbf{d}_y$ contains distances from each scenario to the realised future and
$\mathbf{D}$ contains pairwise distances between scenarios. With
$\boldsymbol{\omega}=(\omega_1,\ldots,\omega_L)^\top$, \textcolor{blue}{the energy score becomes}
\begin{equation}
\operatorname{ES}(Q_x^{h},y) = \boldsymbol{\omega}^{\top}\mathbf{d}_y - \frac{1}{2} \boldsymbol{\omega}^{\top} \mathbf{D} \boldsymbol{\omega}.
\label{eq:energy-matrix}
\end{equation}
While complete-path quality is the primary objective, the induced timestamp-wise marginals should also remain well calibrated. We therefore include the coordinate-averaged CRPS:
\begin{equation}
\operatorname{CRPS}_{\mathrm{marg}}(\mu,y)
=
\frac{1}{h}
\sum_{t=1}^{h}
\left[
\int |z_t-y_t|\,\mathrm{d}\mu(z)
-
\frac{1}{2}
\iint
|z_t-z_t'|
\,\mathrm{d}\mu(z)\,\mathrm{d}\mu(z')
\right].
\label{eq:marginal-crps}
\end{equation}
This evaluates the scalar CRPS at each forecast step and averages the result across all $h$ coordinates. To prevent the predictive mass from collapsing onto only a few scenarios, we additionally regularise the entropy of the restricted distributions. For a forecast horizon $h$, let $\mathcal{S}_h(x)$ denote the set of distinct scenarios after restriction and coalescence, and let $\omega_h(z)$ denote the probability mass assigned to scenario $z\in\mathcal{S}_h(x)$. We define the support-normalised entropy as
\begin{equation}
\mathcal{E}_h(x)
=
-\frac{1}{\log |\mathcal{S}_h(x)|}
\sum_{z\in\mathcal{S}_h(x)}
\omega_h(z)\log \omega_h(z),
\qquad
\bar{\mathcal{E}}(x)
=
\frac{1}{|\mathcal{H}|}
\sum_{h\in\mathcal{H}}
\mathcal{E}_h(x),
\label{eq:entropy}
\end{equation}
where $\mathcal{H}$ is the set of forecast horizons used during training and $|\mathcal{H}|$ is its cardinality. The quantity $\bar{\mathcal{E}}(x)$ therefore measures the mean normalised entropy across the training horizons.

\textcolor{blue}{The training objective combines complete-path energy, marginal CRPS and an entropy barrier}
\begin{equation}
\mathcal{L}
=
\frac{1}{2|\mathcal{H}|}
\sum_{h\in\mathcal{H}}
\left[
\operatorname{ES}_{h}
+
0.25\,
\operatorname{CRPS}_{\mathrm{marg},h}
\right]
+
0.1
\left[
0.35-\bar{\mathcal{E}}
\right]_{+}^{2},
\label{eq:objective}
\end{equation}
where $[r]_{+}=\max(r,0)$ denotes the positive-part operator. The entropy penalty is active only when $\bar{\mathcal{E}}<0.35$, encouraging probability mass to remain distributed across the available scenarios. 

\subsection{Matched control}
\label{sec:matched-controls}

% Deleted wording: \textcolor{red}{isolate the effect of the hierarchical trajectory structure in}
To \textcolor{black}{evaluate the complete representation of} CPSS, we introduce a closely matched \textcolor{black}{global-basis} control, GlobalBasis-64 (GB64). GB64 uses the same frozen TimesFM-2.5 carrier, the same carrier median $m(x)$ and uncertainty scale $c(x)$, and the same budget of $L=64$ weighted trajectories. The key difference lies in how these trajectories are constructed: rather than introducing variation progressively through suffix-supported refinements, GB64 parameterises each trajectory independently over the full forecast horizon using a global cosine basis:
\begin{equation}
\widetilde{Q}_x^{H}
=
\sum_{j=1}^{L}
\widetilde{\omega}_{j}(x)
\,
\delta_{m(x) + c(x) \sum_{k=0}^{7}\gamma_{j,k}(x)\phi_{0,k}},
\qquad
\widetilde{Q}_x^{h}
=
(R_{h:H})_{\#}\widetilde{Q}_x^{H}.
\label{eq:gb64}
\end{equation}
Here, $j$ indexes the GB64 trajectories, $\widetilde{\omega}_{j}(x)$ denotes the learned probability mass assigned to trajectory $j$, and $\gamma_{j,k}(x)$ is its learned coefficient for the $k$-th full-horizon basis function $\phi_{0,k}$. The restriction operator $R_{h:H}$ is the same as that used for CPSS and retains the first $h$ steps of each trajectory.

\textcolor{blue}{GB64 compares the complete representations, with 640,059 trainable parameters for CPSS and 642,624 for GB64. To separate hierarchy from basis geometry, we also compare nested sharing with a fixed rewiring that preserves the local dictionary, coefficient count, conditioner, initial tensors and training batches. Both arms use the same terminal-logit mass map, 640,059 active parameters and zero entropy penalty. Further controls vary suffix support, masses, scenario budget, basis size and refinement locations. A flat local-basis decoder provides an additional system comparison (Appendix~\ref{app:component-analysis}).}

\section{Evaluation Design}
\label{sec:evaluation}

\subsection{Forecast horizons and held-out panels}
\label{sec:evaluation-panels}

We evaluate CPSS across a range of forecast horizons on eight standard time-series benchmarks: ETTh1, ETTh2, ETTm1, ETTm2, Electricity, Traffic, Weather, and Exchange \textcolor{black}{\citep{zhou_informer_2021,wu_autoformer_2021}}. We use $H$ to denote the number of future time steps in a forecast. Since the datasets are sampled at different frequencies, the same value of $H$ corresponds to different physical durations. For example, $H=720$ spans 30 days for the hourly datasets, 7.5 days for the 15-minute ETT datasets, 5 days for Weather, and 720 days for Exchange. \textcolor{blue}{Each experiment uses three training seeds. H12--H96 restrict one H96 head, whereas H192, H336 and H720 use separate heads. An additional horizon analysis restricts only the H720 forecasts, keeping the fitted models fixed.}

The loss scales differ substantially across datasets, so raw scores cannot be averaged directly. We therefore compute a bounded symmetric skill score separately for each dataset and then average the resulting scores across all eight datasets. Let $B_d$ and $C_d$ denote the mean losses of control (GB64) and CPSS, respectively, on dataset $d$. The aggregate skill score is:
\begin{equation}
S
=
\left(\frac{\textcolor{black}{1}}{8}
\sum_{\textcolor{cpssDeepGreen}{d=1}}^{8}
\frac{(B_d-C_d)}
{\frac{|B_d|+|C_d|}{2}+10^{-12}}\right) \times 100 .
\label{eq:skill}
\end{equation}
\textcolor{blue}{Multiplication by $100$ expresses the result in skill points, and division by $8$ weights the datasets equally.} The constant $10^{-12}$ prevents numerical instability when both losses are very small. Positive values indicate lower loss for CPSS, while negative values favour the control. We report $S$ in skill points rather than as a \% improvement and compute paired uncertainty intervals within each dataset.

% We complement this horizon-sweep evaluation with a separate $H=128$ panel containing 96 case-disjoint forecast windows drawn from 12 domains. Experiments on this panel use two training seeds and evaluate complete-path quality, path-dependent quantities, and timestamp-wise forecasting performance. The same panel is also used for the controlled comparison with TimeMCL. Additional comparisons at $H=720$ with methods that use different training or input interfaces are reported separately in the appendix (\textcolor{blue}{\ref{app:external}}).

\textcolor{blue}{The $H=128$ evaluations use 96 joint cases and 192 separate marginal cases from 12 domains, with two fitted seeds. All 12 domains are excluded from the 2,368-record, 37-domain scenario-head training bank. Cases are selected by fixed source-identifier hashes and data-availability rules. These evaluations exclude duplicate cases but permit overlapping windows. The additional 569 context-128 cases exclude full-window overlap with both earlier evaluations and within each source item. Grouped uncertainty analyses keep associated windows together when resampling datasets, domains or source items. Appendix~\ref{app:expanded-evaluation} gives the selection rules, window-overlap checks and supplementary H720 origin-spacing study. The exclusions apply to scenario-head training. Overlap with the frozen carrier's pretraining data has not been verified.}

\subsection{Scoring complete future distributions}
\label{sec:evaluation-scoring}

A probabilistic trajectory forecast can fail at several levels. Its complete trajectories may poorly represent the realised future, distributions of path-dependent quantities may be inaccurate, or the induced marginals may perform poorly at individual forecast steps. We therefore evaluate CPSS from all three perspectives.

\begin{enumerate}[leftmargin=*,topsep=2pt,itemsep=1pt,parsep=0pt,partopsep=0pt]
    \item \textbf{Complete-path quality:}
    We first evaluate the joint distribution over complete trajectories using the energy score defined in Equation~\ref{eq:energy}. For a realised future $y\in\mathbb{R}^{H}$, the energy score compares $y$ with the full weighted set of predicted trajectories while also accounting for dispersion among them. This directly evaluates the quality of the complete predictive distribution rather than only its individual marginals.

    \item \textbf{Path-dependent quantities:}
    Many real-world decisions depend on properties of an entire trajectory rather than on a single forecast step. Let $f:\mathbb{R}^{H}\rightarrow\mathbb{R}$ denote a scalar functional of a trajectory. Applying $f$ to each trajectory in the predictive distribution $Q_x^{H}$ induces the distribution $f_{\#}Q_x^{H}$, where $f_{\#}$ denotes the pushforward under $f$. We consider four functionals: the future maximum, temporal mean, largest absolute one-step change, and fraction of the forecast horizon spent above a pre-specified high threshold.  
    Each induced scalar distribution is evaluated using CRPS.

    \item \textbf{Timestamp-wise quality:}
    Finally, improvements in joint trajectory structure should not come at the expense of the individual forecast marginals. We therefore evaluate the induced timestamp-wise distributions using marginal CRPS, pinball loss, calibration error, coverage error, and the mean absolute error (MAE) of the predictive median.
\end{enumerate}

Together, these three evaluation levels assess the complete future distribution, quantities derived from complete trajectories, and forecast quality at individual lead times.

\section{Results}
\label{sec:results}

\subsection{Effect of forecast horizon}
\label{sec:results-horizon}

CPSS is designed to organise a fixed scenario budget more effectively as the forecast horizon increases. At short horizons, 64 independently parameterised GB64 trajectories can already represent a relatively limited space of future evolutions. As the horizon grows, the same number of trajectories must capture a wider range of possible temporal behaviours. CPSS addresses this setting by introducing variation progressively through its hierarchical suffix-supported structure rather than parameterising every trajectory independently over the full horizon.

\textcolor{blue}{Figure~\ref{fig:horizon-breadth}a shows a clear horizon-dependent crossover.} Using the dataset-balanced skill score defined in Equation~\ref{eq:skill}, CPSS obtains $-5.62$ skill points at $H=12$, $-2.84$ at $H=24$, and $-0.53$ at $H=48$, indicating an advantage for GB64 at short horizons. The ordering reverses at $H=72$, where CPSS reaches $+1.42$ skill points. Its advantage then increases to $+3.35$ at $H=96$, $+6.52$ at $H=192$, $+7.52$ at $H=336$, and $+8.52$ at $H=720$.

\begin{figure}[!h]
\cpssFloatTopGap
\centering
\includegraphics[width=\linewidth]{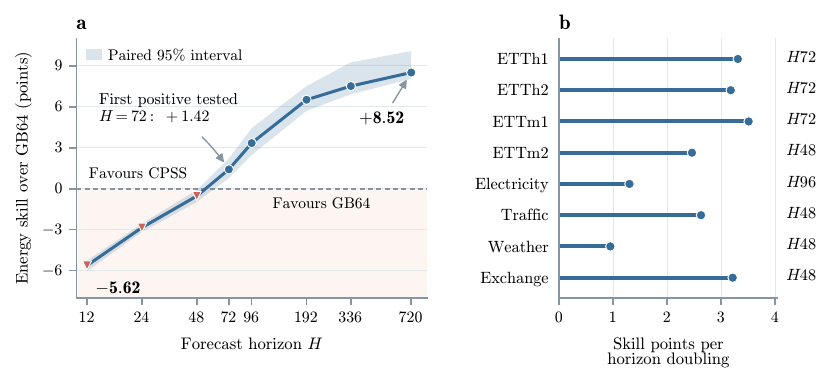}
\cpssFigureCaptionGap
\vspace{-2mm}
\caption{CPSS performance relative to GB64 as the forecast horizon increases. Panel (a) reports the dataset-balanced bounded-symmetric energy skill where positive values favour CPSS, and the shaded region denotes the paired 95\% interval. Panel (b) shows the fitted skill change (\textcolor{black}{in skill points per horizon doubling}) \textcolor{blue}{labelled} with the first forecast horizon achieving positive skill for each dataset.}
\label{fig:horizon-breadth}
\cpssFloatBottomGap
\end{figure}

% Pointer to the now-commented deleted section: \ref{app:multiscale-control} reports exact prefix reduction when one H720 law is restricted to shorter horizons.
\textcolor{blue}{The mixed-head horizon sweep gives a slope of $+2.571$ points per doubling with a 95\% bootstrap confidence interval of $[2.464,2.870]$, obtained by resampling paired cases within each dataset. The trend also holds when the trained heads are fixed. Restricting the H720 forecast distributions to H96, H192, H336 and H720 yields a slope of $+3.258\,[1.920,4.499]$ under paired dataset resampling, reaching $+8.518\,[4.631,11.744]$ at H720. Thus, the growing advantage over GB64 also appears within one terminal forecast (Appendix~\ref{app:single-head-results}).}

\subsection{\textcolor{blue}{Components and prefix computation}}
\label{sec:results-components}

\textcolor{blue}{Nested sharing improves energy by $+0.411\,[0.222,0.568]$ skill points over the matched rewiring, with positive estimates in all eight datasets and all three seeds. The estimate is $+0.321\,[0.093,0.548]$ when the four ETT datasets are grouped as one family. With geometry, capacity, initialisation, mass parameterisation and training protocol matched, this experiment identifies a positive predictive contribution from the sharing arrangement.}

\textcolor{blue}{Exact shared prefixes make CPSS forecasts memory-efficient to evaluate at shorter planning horizons. At H336, its 64 terminal trajectories coalesce into at most 16 distinct prefixes, while the evaluated flat local-basis decoder retains 64 in every checked case and seed. For an issued CPSS forecast, lossless aggregation preserves the restricted predictive distribution, cuts incremental scoring memory from 353 MB to 22 MB, and makes the energy-plus-marginal-CRPS operation $1.78\times$ as fast as unmerged CPSS scoring. A matched implementation test also reduced CPSS head time from 67.32 ms to 3.18 ms through basis caching and vectorisation, using the same frozen checkpoints (Appendix~\ref{app:prefix-computation}). These savings complement the positive predictive contribution from nested sharing.}

\textcolor{blue}{CPSS improves maximum-ramp CRPS by $+12.233\,[4.569,20.393]$ skill points over relaxed suffix support while preserving exact shared prefixes. At H720, the flat local-basis model and relaxed-suffix variant gain $2.069\,[1.136,2.892]$ and $+2.793\,[1.520,3.921]$ energy skill points over CPSS, respectively. Replacing branch probabilities with terminal logits improves energy by $+0.070\,[0.004,0.136]$ points. Appendix~\ref{app:component-analysis} separates the matched-sharing and suffix-support interventions and reports the budget, basis-size, schedule and entropy sensitivities.}

\subsection{Comparison with TimeMCL}
\label{sec:results-timemcl}

\textcolor{blue}{On the 96-case $H=128$ evaluation, CPSS reduces complete-path energy by $6.69\%\,[1.96,9.67]$ and four-functional CRPS by $11.18\%\,[2.32,19.14]$ relative to TimeMCL (Table~\ref{tab:timemcl-h128}). CPSS's variogram loss is $5.78\%$ higher than TimeMCL's, with a loss-reduction interval of $[-14.49,-0.14]$. The variogram score examines moments of lagged increments, complementing complete-path energy and the selected path functionals. Appendix~\ref{app:review-interfaces} broadens H720 evaluation to four external interfaces. The evaluated TimePrism and Toto interfaces favour CPSS, while the TimeMCL and TACTiS-2 intervals include zero. Their training and forecasting interfaces differ, so these comparisons complement the matched component tests.}

\begin{table}[t]
\cpssFloatTopGap
\centering
\small
\color{black}
\setlength{\tabcolsep}{6pt}
\caption{\textcolor{black}{CPSS relative to the controlled TimeMCL carrier adapter \textcolor{blue}{on the 96-case, 12-domain $H=128$ evaluation}, with seeds 11 and 22. Values show ordinary relative loss reductions, and brackets show \textcolor{blue}{paired 95\% bootstrap confidence intervals} from resampling domains and cases within domains while holding seeds fixed.}}
\label{tab:timemcl-h128}
\vspace{2mm}
\begin{tabular}{lrr}
\toprule
Metric & CPSS loss reduction (\%) & 95\% interval \\
\midrule
\textcolor{blue}{Energy} & $+6.69$ & $[1.96,9.67]$ \\
Four-functional CRPS & $+11.18$ & $[2.32,19.14]$ \\
Variogram & $-5.78$ & $[-14.49,-0.14]$ \\
\bottomrule
\end{tabular}
\cpssFloatBottomGap
\end{table}

\begin{table}[!h]
\vspace{-4mm}
\centering
\small
\setlength{\tabcolsep}{4pt}
\caption{\textcolor{blue}{Path-dependent probabilistic forecasting on the 96-case, 12-domain $H=128$ evaluation.} \textcolor{blue}{Values report relative CRPS reductions of CPSS over GB64, with 95\% intervals in a separate column.} \textcolor{black}{\textcolor{blue}{The loss columns} average cases and both seeds within each domain, then weight the 12 domains equally. Maximum, mean and ramp CRPS use trajectories centred by the history median and scaled by its interquartile range, while duration is a fraction. The composite averages four baseline-normalised losses, giving GB64 a reference value of one. Relative reductions are $100(1-C/B)$, computed from unrounded losses.}} \vspace{1mm}
\label{tbl:path-dependent}
\vspace{2mm}
\begin{tabular}{lrrrr}
\toprule
Path quantity & \textcolor{black}{GB64 loss} & \textcolor{black}{CPSS loss} & \textcolor{blue}{Reduction (\%)} & \textcolor{blue}{95\% interval} \\
\midrule
Future maximum & \textcolor{black}{$1.3924$} & \textcolor{black}{$1.1296$} & $+18.87$ & \textcolor{blue}{$[11.92,26.83]$} \\
Temporal mean & \textcolor{black}{$0.3080$} & \textcolor{black}{$0.2662$} & $+13.57$ & \textcolor{blue}{$[6.11,18.46]$} \\
Maximum one-step ramp & \textcolor{black}{$1.2473$} & \textcolor{black}{$0.9475$} & $\mathbf{+24.03}$ & \textcolor{blue}{$[14.84,38.34]$} \\
High duration & \textcolor{black}{$0.0678$} & \textcolor{black}{$0.0605$} & $+10.74$ & \textcolor{blue}{$[-17.10,22.61]$} \\
\midrule
Equal-functional composite & \textcolor{black}{$1.0000$} & \textcolor{black}{$0.8320$} & $+16.80$ & \textcolor{blue}{$[10.62,22.36]$} \\
\bottomrule
\end{tabular}
\cpssFloatBottomGap
\end{table}

\subsection{Path-dependent forecast quality}
\label{sec:results-functionals}

\textcolor{blue}{On the 96-case $H=128$ evaluation, CPSS improves the four-functional CRPS composite over GB64 by $16.80\%\,[10.62,22.36]$. The individual point estimates are positive, with the largest improvement for maximum one-step ramp, $24.03\%\,[14.84,38.34]$. The high-duration estimate is $10.74\%\,[-17.10,22.61]$, and its confidence interval includes zero (Table~\ref{tbl:path-dependent}).}

\textcolor{blue}{The improvement in the four-functional CRPS composite also holds across 569 additional forecast cases. CPSS reduces it by $3.921\%\,[0.975,21.106]$ over GB64 and $2.926\%\,[0.365,19.352]$ over TimeMCL under domain-and-item resampling, with positive reductions for both seeds. The 569-case evaluation uses context 128 throughout, while the 96-case evaluation used contexts 128, 256 and 512. The composite gain is smaller in the 569-case evaluation, where threshold duration contributes most to the improvement. Appendix~\ref{app:h128-expanded-results} reports the complete metrics under both aggregation conventions, including the energy and variogram comparisons with TimeMCL.}

\subsection{Marginal forecasting quality}
\label{sec:results-marginal}

Table~\ref{tbl:marginal} evaluates the timestamp-wise marginals induced by each method. CPSS achieves a pinball loss of $0.2614$, median MAE of $0.6040$, calibration $L_1$ error of $0.0441$, and 80\% coverage error of $0.0284$. The pinball loss and median MAE are lower than those of TiRex-2~\citep{podest_tirex_2026}, Chronos-2~\citep{ansari_chronos_2025}, Moirai-2-small~\citep{liu_moirai_2026}, Toto2-22M~\textcolor{black}{\citep{khwaja_toto_2026}}, and FlowState r1.1~\textcolor{black}{\citep{graf_flowstate_2025}} on this panel. The frozen TimesFM-2.5 carrier remains slightly stronger on the marginal metrics, with a pinball loss of $0.2528$ and median MAE of $0.5919$. Performance close to the frozen carrier indicates that the gains in complete-path forecasting are achieved while largely preserving marginal forecast quality.

\begin{table}[!h]
\cpssFloatTopGap
\centering
\caption{\textcolor{blue}{Marginal forecasting on the separate 192-case, 12-domain $H=128$ evaluation. Lower values indicate better performance.} \textcolor{black}{Bold values denote the lowest score among the displayed methods.}}
\label{tbl:marginal}
\vspace{2mm}
\footnotesize
\setlength{\tabcolsep}{4pt}
\renewcommand{\arraystretch}{1.05}
\color{black}
\begin{tabular}{lcccc}
\toprule
Method & Pinball $\downarrow$ & Median MAE $\downarrow$ & Calibration $L_1$ $\downarrow$ & 80\% coverage error $\downarrow$ \\
\midrule
% \textcolor{blue}{TimesFM-2.5} & \textcolor{blue}{\textbf{0.2528}} & \textcolor{blue}{\textbf{0.5919}} & \textcolor{blue}{\textbf{0.0390}} & \textcolor{blue}{\textbf{0.0278}} \\
TiRex-2          & 0.3215 & 0.7431 & 0.0647 & 0.0818 \\
Chronos-2        & 0.3394 & 0.7997 & 0.0692 & 0.0776 \\
Moirai-2-small   & 0.3420 & 0.7814 & 0.0770 & 0.1007 \\
Toto2-22M        & 0.3566 & 0.8250 & 0.0767 & 0.0851 \\
FlowState r1.1   & 0.3687 & 0.8457 & 0.0937 & 0.1924 \\
GB64            & 0.2660 & \textcolor{blue}{\textbf{0.5945}} & 0.0722 & 0.1983 \\
% \textcolor{red}{Uniform-GB64}    & \textcolor{red}{0.2648} & \textcolor{red}{\textbf{0.5914}} & \textcolor{red}{0.0689} & \textcolor{red}{0.1961} \\
\textbf{CPSS}   & \textcolor{blue}{\textbf{0.2614}} & 0.6040 & \textcolor{blue}{\textbf{0.0441}} & \textcolor{blue}{\textbf{0.0284}} \\
\bottomrule
\end{tabular}
\cpssFloatBottomGap
\vspace{2mm}
\end{table}

% \textcolor{red}{Finally, GB64 and Uniform-GB64 isolate the contribution of learned scenario masses. Their pinball losses are $0.2660$ and $0.2648$, respectively, while their median MAEs are $0.5945$ and $0.5914$. The small differences between the two controls suggest that learning the scenario masses has limited influence on marginal accuracy. We therefore use Uniform-GB64 only as an ablation of the scenario-mass parameterisation, and refrain from explaining CPSS's horizon-dependent gains.}
\textcolor{blue}{Relative to GB64, CPSS improves pinball loss, calibration and 80\% coverage error, while GB64 has a slightly lower median MAE (Table~\ref{tbl:marginal}).}

\section{Discussion and Conclusion}
\label{sec:discussion-and-conclusion}

\subsection{\textcolor{blue}{Representation and computation}}
\textcolor{blue}{CPSS combined a measurable predictive contribution from nested sharing with exact progressive scenario refinement. Its advantage over GB64 increased with horizon even within the same H720 forecast distribution. Larger scenario and basis budgets improved energy and used more parameters in the tested configurations. Exact prefix sharing provided a complementary computational benefit by reducing the number of scenario entries needed for shorter-horizon evaluation. Aggregating identical prefixes preserved the predictive distribution and prefix-dependent objectives while reducing measured scoring memory and time.}

\subsection{\textcolor{blue}{Evidence and scope}}
\textcolor{blue}{The 96-case H128 evaluation showed energy and path-functional gains over GB64 and TimeMCL. The 569-case evaluation also showed a positive functional-composite gain under grouped resampling, with a smaller magnitude. Sensitivity studies covered 32--128 scenarios, two--eight basis functions and three schedules. The experiments evaluated univariate forecasts with fixed branching schedules. Multivariate forecasting, adaptive branching and consistency between separately trained heads remained open directions.}

\subsection{\textcolor{blue}{Conclusion}}
\textcolor{blue}{We developed the Conditional Projective Scenario System (CPSS) to turn marginal forecasts from a frozen model into weighted complete trajectories with exact shared prefixes. Matched experiments isolated a predictive contribution from nested sharing, and prefix aggregation reduced shorter-horizon scoring costs without changing the predictive distribution. The advantage over GB64 also increased as the forecast horizon grew. Together, these results support CPSS as a compact representation for long-horizon joint and path-dependent forecasting.}

\clearpage
\endgroup

\section*{AI-use Statement}

The authors used LLMs (GPT-5.6 Sol, GPT-6 Astra, GPT-6.1 Sol) for code assistance, evidence extraction, manuscript restructuring, and prose review. The authors checked scientific claims, numerical values, citations, figures, and final wording against preserved experimental artefacts.

\section*{Ethics Statement}

This work uses existing time-series benchmark datasets and does not involve human participants, personal data collection, or interventions. CPSS is intended as a methodological contribution to probabilistic forecasting; any deployment in high-stakes settings such as energy, weather, or financial decision-making would require domain-specific validation, calibration, and appropriate human oversight.

\section*{Reproducibility Statement}

\textcolor{blue}{\ref{app:protocol} gives the experimental protocols, and \ref{app:review-evidence} details the component controls, training exclusions, grouped uncertainty, additional evaluations and computational measurements.} The model construction and training objective are given explicitly in Sections~\ref{sec:method} and~\ref{sec:evaluation}. Code and experiment configurations will be released with the final publication.

{\small
\color{black}
\bibliography{references}
\bibliographystyle{iclr2027_conference}
}

\appendix

% Accepted appendix text is black. Removed material is preserved in red in
% artifacts/appendix_compaction_20260921/removed_material.tex (not compiled here).
\renewcommand\theHtable{appendix.\Alph{section}.\arabic{table}}
\renewcommand\theHfigure{appendix.\Alph{section}.\arabic{figure}}
\renewcommand\thesection{Appendix \Alph{section}}
\renewcommand\thesubsection{\Alph{section}.\arabic{subsection}}
\renewcommand\thetable{\Alph{section}.\arabic{table}}
\renewcommand\thefigure{\Alph{section}.\arabic{figure}}
\setcounter{table}{0}
\setcounter{figure}{0}
\makeatletter
\@addtoreset{table}{section}
\@addtoreset{figure}{section}
\makeatother

\begingroup
\color{black}
\section{Experimental Details}
\label{app:protocol}

\subsection{Data and evaluation panels}

\textcolor{blue}{The evaluation comprises the horizon sweep and separate joint and marginal H128 evaluations.} The horizon sweep contains 1,480 context-512 cases from ETTh1, ETTh2, ETTm1, ETTm2 \textcolor{cpssDeepGreen}{\citep{zhou_informer_2021}}, Electricity, Traffic, Weather and Exchange \textcolor{cpssDeepGreen}{\citep{wu_autoformer_2021}}, with seeds 11, 22 and 33. Eight forecast origins per dataset are crossed with the selected channels in Table~\ref{tbl:appendix-data}. Origins lie within the source test split and exclude previously used origin identifiers. H12--H96 restrict the H96 forecasts; H192, H336 and H720 use separately trained terminal heads. \textcolor{blue}{Each terminal head defines a consistent family under restriction, while separately trained heads have no imposed equality constraint.} Horizons count native time steps: H720 spans 30 days for hourly series, 7.5 days for ETTm, five days for Weather and 720 days for Exchange.

The H128 joint, path-functional and TimeMCL comparisons use 96 cases, eight per domain, with seeds 11 and 22. The marginal benchmark uses a separate 192-case panel, with 16 cases per domain. Both panels use contexts 128, 256 or 512 and contain Australian Electricity Demand, Bitcoin with missing values, CDC FluView ILINet, COVID-19 Energy, GFC17 Electricity Load, NN5 Daily with missing values, Oikolab Weather, Pedestrian Counts, Residential Load Power, Tourism Monthly, Traffic Hourly and Wind Power \textcolor{cpssDeepGreen}{from the GIFT-Eval Pretrain collection~\citep{salesforce_gifteval_2024}}. Their case identifiers (domain, series, channel, forecast origin and context) are disjoint, although windows can overlap in time.

% \begin{table}[H]
% \centering
% \small
% \color{cpssDeepGreen}
% \setlength{\tabcolsep}{4pt}
% \caption{\textcolor{cpssDeepGreen}{Horizon-panel sampling. Channels shows available/selected counts; cases are univariate forecasts at context 512, with eight forecast origins per selected channel. Exact test-split row boundaries are provided in the repository.}}\vspace{2mm}
% \label{tbl:appendix-data}
% \begin{tabular}{llrr}
% \toprule
% Dataset & Sampling interval & Channels & Cases \\
% \midrule
% ETTh1 & 1 hour & 7/7 & 56 \\
% ETTh2 & 1 hour & 7/7 & 56 \\
% ETTm1 & 15 minutes & 7/7 & 56 \\
% ETTm2 & 15 minutes & 7/7 & 56 \\
% Electricity & 1 hour & 321/64 & 512 \\
% Traffic & 1 hour & 862/64 & 512 \\
% Weather & 10 minutes & 21/21 & 168 \\
% Exchange & 1 day & 8/8 & 64 \\
% \bottomrule
% \end{tabular}
% \end{table}

\begin{table}[H]
\centering
\small
\color{cpssDeepGreen}
\setlength{\tabcolsep}{15pt}
\caption{\textcolor{cpssDeepGreen}{
Sampling configuration for the long-horizon benchmark. All forecasts use context length 512 and eight forecast origins per selected channel.}}
\vspace{2mm}
\label{tbl:appendix-data}
\begin{tabular}{llrr}
\toprule
Dataset & Sampling interval & Channels (total/used) & Cases \\
\midrule
ETTh1       & 1 hour     & 7/7     & 56  \\
ETTh2       & 1 hour     & 7/7     & 56  \\
ETTm1       & 15 minutes & 7/7     & 56  \\
ETTm2       & 15 minutes & 7/7     & 56  \\
Electricity & 1 hour     & 321/64  & 512 \\
Traffic     & 1 hour     & 862/64  & 512 \\
Weather     & 10 minutes & 21/21   & 168 \\
Exchange    & 1 day      & 8/8     & 64  \\
\bottomrule
\end{tabular}
\end{table}
\subsection{Model and training details}

The horizon-sweep and H128 experiments use their respective training configurations. Within each comparison, competing heads receive the same carrier information and optimisation schedule. Only the scenario head is trained while TimesFM-2.5 remains frozen. Table~\ref{tbl:appendix-training} summarises the model and optimisation settings.

The horizon-sweep loss is Equation~\ref{eq:objective} averaged over training history--future pairs. 
% GeometryMatched matches the suffix dictionary and approximate parameter budget, while decoder factorisation and the support used for entropy normalisation differ from CPSS. 
The TimeMCL adapter retains its relaxed winner-takes-all objective.

For H128 functional scores, paths and outcomes are centred by the history median $b_x$ and scaled by $s_x=\max\{\operatorname{IQR}(x),10^{-6}\max(1,|b_x|)\}$. The functionals are maximum, mean, maximum absolute one-step ramp and the fraction above $1$ in these normalised units. The composite averages their CRPS values after dividing each by its GB64 equal-domain mean loss. Variogram scoring uses power $1/2$ and lags 1, 4, 16 and 32, weighted by inverse lag.

\begin{table}[H]
\centering
\small
\color{black}
\setlength{\tabcolsep}{4pt}
\caption{\textcolor{black}{Scenario-head configurations. Locations and training restrictions are multiplied by $H/128$ and rounded half upward for terminal horizon $H$.}}\vspace{2mm}
\label{tbl:appendix-training}
\begin{tabular}{>{\raggedright\arraybackslash}p{0.24\linewidth}>{\raggedright\arraybackslash}p{0.70\linewidth}}
\toprule
Setting & Configuration \\
\midrule
Training data & GiftEvalPretrain: 36 domains for the horizon sweep; 37 for H128 \\
Training contexts & Horizon sweep: 96, 128, 256, 512; H128: 128, 256, 512 \\
Updates and batches & 1,000 updates; 16 windows per batch; final checkpoint evaluated \\
Optimiser & AdamW; $(\beta_1,\beta_2)=(0.9,0.95)$; weight decay $0.01$; gradient-norm clipping at $1$ \\
Learning rate & $3\times10^{-4}$ peak, 50-update warm-up, cosine decay to $3\times10^{-5}$ \\
Conditioner inputs & 64 resampled history values and 32 values from each carrier quantile $q_{0.1}$, $q_{0.5}$ and $q_{0.9}$: 160 inputs \\
Conditioner network & Two width-512 affine layers, each with SiLU and layer normalisation \\
CPSS support and basis & 64 leaves, 127 nodes; cosine frequencies $k=0,1,2,3$ per node with tanh-bounded coefficients \\
Suffix starts & $(0,4,8,16,32,64,96)\,H/128$ \\
Training restrictions & $(16,32,64,96,128)\,H/128$ \\
Basis normalisation & $\kappa_{a,0}=(H-a)^{-1/2}$; $\kappa_{a,k}=\sqrt{2/(H-a)}$ for $k>0$ \\
GB64 decoder & Eight full-horizon cosine components per path; flat softmax masses \\
% GeometryMatched decoder & Same suffix dictionary as CPSS; rank-16 factorised path coefficients and flat softmax masses \\
Trainable parameters & CPSS: 640,059 and GB64: 642,624 \\ % ; GeometryMatched: 638,464 \\
\bottomrule
\end{tabular}
\end{table}

Horizon-sweep losses average cases and seeds within dataset before applying Equation~\ref{eq:skill} and weighting the eight datasets equally. H128 reductions are $100(1-\overline C/\overline B)$, with risks averaged within domain and then equally across domains. H128 intervals use 10,000 paired resamples of domains followed by cases within domains; horizon-sweep intervals resample paired cases within dataset. \textcolor{blue}{All intervals hold the training seeds fixed.}

\begingroup
\color{black}

\section{Horizon Results}
\label{app:dataset-horizon}

\subsection{Complete Forecast Example}
\label{app:trajectory}

Figure~\ref{fig:trajectory-examples} shows a representative H720 ETTm1 forecast selected using only the observed history and forecast statistics.
\par\endgroup

\begin{figure}[H]
\centering
\includegraphics[width=\linewidth]{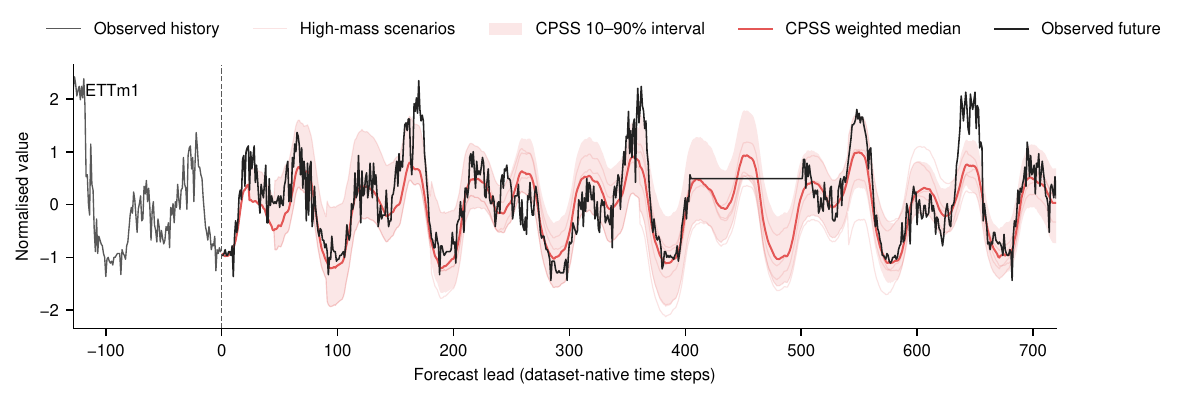}
\caption{A target-blind complete H720 CPSS forecast from ETTm1. The plot shows the final 128 observed context values, five high-mass trajectories, the weighted 10--90\% interval, the CPSS weighted marginal median, and the subsequently revealed future. The case was selected without target access and illustrates recurring curves, changing path spread, and ill-timed peaks.}
\label{fig:trajectory-examples}
\end{figure}

\par\endgroup

\subsection{Dataset-wise results}

\begin{table}[!h]
\centering
\small
\color{black}
\setlength{\tabcolsep}{8pt}
\caption{\textcolor{black}{Dataset-wise bounded-symmetric \textcolor{blue}{energy} skill of CPSS over GB64.}}\vspace{2mm}
\label{tbl:dataset-horizon}
\begin{tabular}{lrrrrrrrr}
\toprule
Dataset & H12 & H24 & H48 & H72 & H96 & H192 & H336 & H720 \\
\midrule
ETTh1 & -5.56 & -3.85 & -1.26 & +1.60 & +3.51 & +7.76 & +10.43 & +12.06 \\
ETTh2 & -5.92 & -2.95 & -1.14 & +0.55 & +3.32 & +8.36 & +10.78 & +10.61 \\
ETTm1 & -6.18 & -3.04 & -2.20 & +0.22 & +3.22 & +8.09 & +10.91 & +12.92 \\
ETTm2 & -4.36 & -1.44 & +0.59 & +1.98 & +3.12 & +5.81 & +7.73 & +10.19 \\
Electricity & -7.18 & -3.85 & -2.00 & -0.36 & +0.84 & +4.32 & \(\approx 0\) & \(\approx 0\) \\
Traffic & -4.47 & -1.96 & +0.53 & +3.02 & +6.08 & +8.44 & +9.69 & +9.07 \\
Weather & -6.86 & -2.88 & \(\approx 0\) & \(\approx 0\) & \(\approx 0\) & \(\approx 0\) & \(\approx 0\) & \(\approx 0\) \\
Exchange & -4.40 & -2.76 & +1.25 & +4.37 & +6.70 & +9.39 & +10.65 & +13.29 \\
\midrule
Equal-dataset mean & -5.62 & -2.84 & -0.53 & +1.42 & +3.35 & +6.52 & +7.52 & +8.52 \\
\bottomrule
\end{tabular}
\end{table}

Table~\ref{tbl:dataset-horizon} reports the complete CPSS-versus-GB64 energy sequence. Positive values favour CPSS. Every dataset has a positive fitted slope per horizon doubling and a positive long-minus-short difference. A leave-one-dataset-out analysis retains a positive aggregate slope under every omission. \textcolor{blue}{The horizon-dependent trend is consistent across datasets, although gains are small for Weather and late-horizon Electricity.}

\begingroup
\color{black}
\subsection{Aggregate uncertainty intervals}

\begin{table}[H]
\centering
\small
\setlength{\tabcolsep}{16pt}
\caption{\textcolor{black}{CPSS \textcolor{blue}{Energy} skill over GB64 (out of eight datasets) with paired within-dataset case-bootstrap 95\% intervals, holding seeds fixed. Positive values favour CPSS.}}\vspace{2mm}
\label{tbl:headline-full}
\begin{tabular}{rrrr}
\toprule
Horizon & Skill (points) & 95\% interval \\
\midrule
H12 & $-5.617$ & $[-6.026,-5.257]$ \\
H24 & $-2.842$ & $[-3.163,-2.557]$ \\
H48 & $-0.529$ & $[-0.960,-0.095]$ \\
H72 & $+1.422$ & $[0.785,2.221]$ \\
H96 & $+3.349$ & $[2.475,4.441]$ \\
H192 & $+6.522$ & $[5.711,7.523]$ \\
H336 & $+7.524$ & $[6.931,9.259]$ \\
H720 & $+8.518$ & $[8.055,10.088]$ \\
\bottomrule
\end{tabular}
\end{table}

Table~\ref{tbl:headline-full} gives the aggregate skill and paired 95\% intervals. H72 is the first tested horizon with positive aggregate skill. H96 is the first with positive point estimates on all eight datasets.

\section{Additional Empirical Results}
\label{app:external}

\subsection{TimeMCL at H128}

\begin{table}[H]
\centering
\small
\color{cpssDeepGreen}
\caption{\textcolor{cpssDeepGreen}{
CPSS relative to the TimeMCL carrier adapter on the 96-case, 12-domain
$H=128$ \textcolor{blue}{evaluation}. \textcolor{blue}{Values are relative loss reductions, with positive values favouring CPSS.}}}
\label{tbl:appendix-timemcl-h128}
\vspace{2mm}
\begin{tabular}{lrr}
\toprule
Metric & CPSS loss reduction (\%) & 95\% interval \\
\midrule
\textcolor{blue}{Energy} & $+6.69$ & $[1.96,9.67]$ \\
Four-functional CRPS & $+11.18$ & $[2.32,19.14]$ \\
\bottomrule
\end{tabular}
\end{table}

On the 96-case H128 \textcolor{blue}{evaluation}, CPSS reduces energy by $6.69\%$ (paired 95\% interval $[1.96,9.67]$) and path-functional CRPS by $11.18\%$ relative to the TimeMCL carrier adapter. Both methods receive the same carrier-derived inputs and produce 64 complete trajectories \textcolor{cpssDeepGreen}{(Table~\ref{tbl:appendix-timemcl-h128})}.

\subsection{Complementary evaluations}

As an additional point-forecast comparison, we evaluate the weighted marginal median of CPSS at $H=720$ (shown in Table~\ref{tbl:appendix-point}). It reduces dataset-balanced MAE relative to seasonal ARIMA, LightGBM, XGBoost~\textcolor{black}{\citep{chen_xgboost_2016}}, xLSTM~\textcolor{black}{\citep{beck_xlstm_2024}} and an InceptionTime-style regressor~\textcolor{black}{\citep{fawaz_inceptiontime_2020}} by $15.07\%$, $32.06\%$, $32.02\%$, $10.91\%$ and $20.16\%$, respectively. This indicates that modelling a distribution over complete trajectories does not come at the expense of competitive deterministic forecasting.

\begin{table}[H]
\centering
\small
\color{black}
\caption{\textcolor{black}{H720 point-forecast comparison using the CPSS weighted marginal median. Values are dataset-balanced relative MAE reductions; positive values favour CPSS.}}
\label{tbl:appendix-point}
\vspace{2mm}
\begin{tabular}{lrr}
\toprule
Comparator & MAE reduction (\%) & 95\% interval \\
\midrule
Seasonal ARIMA & +15.07 & $[13.40,23.07]$ \\
LightGBM & +32.06 & $[29.27,40.17]$ \\
XGBoost & +32.02 & $[29.15,40.39]$ \\
xLSTM & +10.91 & $[8.40,14.73]$ \\
InceptionTime-style regressor & +20.16 & $[18.37,28.55]$ \\
\bottomrule
\end{tabular}
\end{table}

The complete predictive distribution also improves the prospective decision benchmark relative to GB64. Across allocation, exceedance-duration, peak and ramp decisions at $H=192$, $H=336$ and $H=720$, aggregate regret decreases from $4.401$ for GB64 to $4.107$ for CPSS, corresponding to a $6.69\%$ reduction with 95\% interval $[2.64,39.89]$.

CPSS also retains substantial scenario diversity at $H=720$. Its mean effective support is $43.21$ of 64 scenarios, compared with $37.61$ for GB64; normalised weight entropy is $0.904$ versus $0.870$, and weighted pairwise path distance is $0.833$ versus $0.338$. These diagnostics therefore indicate that CPSS uses its finite scenario set to represent distinct possible futures rather than concentrating most probability mass on a small number of near-identical trajectories.
\par\endgroup

% Red review material is retained in the source but omitted from the PDF.
% \clearpage
%
% \begingroup
% \color{red}
% \section{Deleted Sections}
% \label{app:deleted-sections}
% \setcounter{equation}{0}
% \renewcommand\theequation{\Alph{section}.\arabic{equation}}
% \renewcommand\theHequation{deleted.\arabic{equation}}
%
% The material below was removed or replaced during the appendix restructuring and is retained here in red for review. The revised presentation remains in Appendices A--E.
%
% \input{deleted_sections}
% \endgroup

% Included only by cpss-revised.tex. All additions are shown in blue.
\clearpage
\begingroup
\color{blue}
\section{Component Tests and Expanded Evaluation}
\label{app:review-evidence}

\subsection{Matched components and sensitivity}
\label{app:component-analysis}

We evaluated 16 configurations with seeds 11, 22 and 33, for 48 fits. Each used 1,000 updates, the final checkpoint, the same batch schedule as the initial study and hash-matched training quantiles. These fits, including a new CPSS reference, used float32, whereas the earlier checkpoints used bfloat16. Component comparisons therefore use this new reference. Evaluation used the 1,480 context-512 H720 cases from the horizon sweep. Losses were averaged across seeds within dataset before computing bounded-symmetric skill. We used 10,000 paired dataset bootstrap draws and additional 720- and 1,440-observation block sensitivities that kept channels at an origin together. Intervals are pointwise and condition on the fitted seeds.

The direct sharing comparison kept the suffix dictionary, coefficient count, conditioner, terminal probability map, initial tensors and training batches identical. Both arms had 640,059 active parameters. A fixed permutation with seed 20261106 reassigned leaves to intermediate nodes at each depth, changing nested ancestry while preserving node usage counts and the basis functions. Both arms used 63 free terminal logits and one fixed zero logit, followed by softmax. The entropy penalty was disabled in both arms because their prefix groupings differed. We added this entropy-matched comparison after the initial sharing test.

Nested sharing improved energy by $+0.411\,[0.222,0.568]$ points, with positive estimates across all eight datasets and all three seeds. The seed effects were $+0.512$, $+0.303$ and $+0.416$. Treating the four ETT datasets as one family gave $+0.321\,[0.093,0.548]$ across five families. The 720- and 1,440-observation block intervals were $[0.351,0.542]$ and $[0.363,0.555]$.

\begin{table}[!h]
\centering\small\color{blue}
\caption{Component and sensitivity comparisons. Energy skill is relative to the new CPSS reference, so positive values favour the modified configuration. The 95\% intervals use dataset bootstrap resampling. Each row has three fitted seeds. Entropy-sensitivity results are summarised in the text below.}
\label{tab:review-components}
\vspace{2mm}
\setlength{\tabcolsep}{4pt}
\begin{tabular}{lrrr}
\toprule
Configuration & \shortstack{Active\\parameters} & \shortstack{Energy skill\\(points)} & 95\% interval\\
\midrule
CPSS reference & 640,059 & $0$ & ---\\
Terminal logits & 640,059 & $+0.070$ & $[0.004,0.136]$\\
Rewired sharing and terminal logits & 640,059 & $-0.337$ & $[-0.467,-0.186]$\\
Uniform masses & 607,740 & $+0.046$ & $[-0.052,0.151]$\\
Relaxed suffix support & 640,059 & $+2.793$ & $[1.520,3.921]$\\
32 scenarios & 492,315 & $-1.976$ & $[-2.702,-1.065]$\\
128 scenarios & 935,547 & $+1.743$ & $[0.971,2.463]$\\
Two basis functions per node & 509,757 & $-2.293$ & $[-3.225,-1.222]$\\
Eight basis functions per node & 900,663 & $+2.111$ & $[1.099,3.041]$\\
Uniform refinement schedule & 640,059 & $-0.269$ & $[-0.417,-0.105]$\\
Later refinement schedule & 640,059 & $-0.606$ & $[-0.898,-0.315]$\\
Terminal logits and zero entropy & 640,059 & $+0.073$ & $[0.006,0.140]$\\
Rewired logits and zero entropy & 640,059 & $-0.338$ & $[-0.468,-0.187]$\\
\bottomrule
\end{tabular}
\end{table}

The reference CPSS model maintained stable H720 Energy performance when the entropy penalty was removed or its threshold increased from 0.35 to 0.70. Disabling entropy regularisation also preserved the relaxed-suffix comparison.

The uniform-mass implementation allocated 640,059 parameters but did not use its mass outputs. Budget changes interpolated the original split fractions to five or seven splits. The uniform schedule placed six splits evenly between $H/32$ and $3H/4$. The later schedule multiplied the original nonzero starts by 1.25 while keeping them below $H$. The original schedule outperformed both alternatives. Larger scenario and basis budgets improved energy while increasing capacity. Exact prefix sharing provides a complementary computational benefit by reducing the number of scenario entries used to score a given terminal forecast at shorter horizons (Appendix~\ref{app:prefix-computation}).

\begin{samepage}
\noindent\textbf{Separating architectural contributions.}~
We tested nested ancestry and exact suffix support separately. With local basis geometry held fixed, the matched ancestry comparison identified a predictive contribution from hierarchical sharing. The suffix-support comparison measured how enforcing prescribed prefix identities affected predictive scores and enabled lossless aggregation. Exact support improved maximum-ramp CRPS, while relaxation improved energy. Table~\ref{tab:review-direct-metrics} reports joint, path-functional and marginal scores for both interventions. The relaxed variant extended each cosine to earlier coordinates without changing its values on the original suffix, frequency or normalisation. Both suffix effects persisted without entropy regularisation.
\par
\end{samepage}

\begin{table}[!h]
\centering\small\color{blue}
\caption{Matched-sharing and suffix-support interventions in skill points. Panel (a) compares nested ancestry with fixed rewiring under the same local dictionary. Panel (b) compares exact with relaxed suffix support, changing where each basis function is active. Positive values favour nested sharing in (a) and exact suffix support in (b).}
\label{tab:review-direct-metrics}
\vspace{2mm}
\setlength{\tabcolsep}{3pt}
\begin{tabular}{lrr}
\toprule
\multicolumn{3}{l}{\textit{(a) Matched ancestry intervention}}\\
Metric & Skill (points) & 95\% interval\\
\midrule
\multicolumn{3}{l}{\textit{Joint scores}}\\
Energy & $+0.411$ & $[0.222,0.568]$\\
Variogram & $+0.106$ & $[0.013,0.257]$\\
\addlinespace[2pt]
\multicolumn{3}{l}{\textit{Path-functional scores}}\\
Maximum CRPS & $+2.168$ & $[0.863,3.496]$\\
Mean CRPS & $-0.961$ & $[-3.446,0.415]$\\
Maximum-ramp CRPS & $-0.286$ & $[-0.558,-0.029]$\\
High-duration CRPS & $+0.731$ & $[-0.495,1.872]$\\
Functional arithmetic mean & $+0.673$ & $[0.306,1.039]$\\
\addlinespace[2pt]
\multicolumn{3}{l}{\textit{Marginal scores}}\\
Marginal CRPS & $+0.060$ & $[-0.073,0.199]$\\
Pinball & $+0.064$ & $[-0.078,0.229]$\\
\bottomrule
\end{tabular}
\par\smallskip
\begin{tabular}{lrr}
\toprule
\multicolumn{3}{l}{\textit{(b) Suffix-support intervention}}\\
Metric & Skill (points) & 95\% interval\\
\midrule
\multicolumn{3}{l}{\textit{Joint scores}}\\
Energy & $-2.793$ & $[-3.921,-1.520]$\\
Variogram & $-2.927$ & $[-6.611,-0.621]$\\
\addlinespace[2pt]
\multicolumn{3}{l}{\textit{Path-functional scores}}\\
Maximum CRPS & $-10.414$ & $[-17.577,-3.339]$\\
Mean CRPS & $+0.230$ & $[-4.745,7.241]$\\
Maximum-ramp CRPS & $+12.233$ & $[4.569,20.393]$\\
High-duration CRPS & $-2.639$ & $[-8.378,3.147]$\\
Functional arithmetic mean & $+2.509$ & $[-0.388,5.740]$\\
\addlinespace[2pt]
\multicolumn{3}{l}{\textit{Marginal scores}}\\
Marginal CRPS & $-2.312$ & $[-3.407,-1.103]$\\
Pinball & $-1.236$ & $[-2.005,-0.429]$\\
\bottomrule
\end{tabular}
\end{table}

The H720 arithmetic mean is not the baseline-normalised H128 composite.

CPSS provided a compact, exact prefix representation in the flat local-basis comparison, with at most 16 distinct H336 prefixes versus 64 for the control (Appendix~\ref{app:prefix-computation}). The previously trained control shared the suffix dictionary and used rank-16 factorised coefficients, terminal softmax masses and 638,464 parameters. Its factorisation and entropy convention differed from CPSS, making this a system comparison separate from the matched ancestry intervention. CPSS had maximum-ramp skill $+1.306\,[0.292,2.375]$ and energy skill $-2.069\,[-2.892,-1.136]$. Maximum-ramp intervals included zero under five-family resampling, $+0.459\,[-0.261,1.630]$, and supplementary H720 evaluation, $+1.050\,[-0.114,2.249]$.

\subsection{Horizon restriction and evaluation separation}
\label{app:single-head-results}
\label{app:expanded-evaluation}

The single-head analysis used only the H720 forecast distributions and their restrictions. It fitted the slope against $\log_2 H$ on $H\in\{96,192,336,720\}$, keeping each dataset's horizon vector together during resampling. Table~\ref{tab:review-single-head} measures the horizon trend with the trained heads held fixed. For comparison, \ref{app:dataset-horizon} reports the mixed-head sweep and its case-bootstrap confidence intervals.

\begin{table}[!h]
\centering\small\color{blue}
\caption{CPSS Energy skill when restricting the same H720 forecast distribution. All intervals use paired dataset resampling. The slope is measured in skill points per horizon doubling.}
\label{tab:review-single-head}
\vspace{2mm}
\setlength{\tabcolsep}{4pt}
\begin{tabular}{lrrrr}
\toprule
Horizon & \multicolumn{2}{c}{Versus GB64} & \multicolumn{2}{c}{Versus flat local basis}\\
\cmidrule(lr){2-3}\cmidrule(lr){4-5}
& Skill & 95\% interval & Skill & 95\% interval\\
\midrule
96 & $-1.061$ & $[-2.532,0.244]$ & $-2.890$ & $[-3.741,-1.881]$\\
192 & $+2.152$ & $[1.150,3.151]$ & $-2.279$ & $[-2.742,-1.574]$\\
336 & $+4.353$ & $[2.384,6.020]$ & $-2.556$ & $[-3.579,-1.384]$\\
720 & $+8.518$ & $[4.631,11.744]$ & $-2.069$ & $[-2.892,-1.136]$\\
Slope & $+3.258$ & $[1.920,4.499]$ & $+0.237$ & $[-0.122,0.647]$\\
\bottomrule
\end{tabular}
\end{table}

The supplementary H720 panel used the same sources, selected channels and context length 512. Starting at the earliest eligible test origin, it used disjoint 720-observation target blocks and excluded exact original origins. Its 1,294 cases covered 67 dataset-level origins. CPSS gained $+6.476\,[2.753,9.963]$ energy points over GB64 and had $-1.250\,[-2.041,-0.494]$ against the flat local-basis control. Because 55 origins overlap target intervals in the original horizon sweep, we treat this as an origin-spacing sensitivity analysis rather than an independent holdout.

The H128 scenario heads were trained on 2,368 records from 37 domains, excluding all 12 H128 evaluation domains. The training-bank hash matched all four CPSS and GB64 run records, and the logged domain choices matched the reconstructed training schedule. The H720 study used a separate 36-domain bank. These checks verify the scenario-head training exclusions. Cross-domain aliases and overlap with the frozen carrier's pretraining data were not checked.

For the 192-case marginal evaluation, candidates used the first 64 records per domain and 17 regularly spaced origins. For the 96-case joint evaluation, candidates used the first 128 records, eligible channels, contexts 128/256/512 and 33 regularly spaced origins. A fixed source-identifier hash order selected eight joint cases per domain after excluding exact marginal-panel tuples. Eligibility required at least 90\% finite history and a fully finite future for the joint panel. This rule excluded duplicate cases but permitted temporal overlap. The window-overlap check found two overlapping target-window pairs within the joint evaluation and seven between the joint and marginal evaluations.

The 569-case H128 evaluation selected cases before forecasting or scoring. Candidate origins were 128, 384, 640 and so on, giving nonoverlapping 256-observation history-plus-target windows within each item. Complete windows intersecting either earlier evaluation were excluded regardless of channel. The same availability criteria applied, and at most one channel was used per item and origin. Source-identifier hashes selected up to 48 cases per domain. Eleven domains supplied 48 cases each and NN5 supplied 41, giving 569 in total. The full-window overlap count was zero within source items and against both earlier evaluations. Nonoverlapping windows may still be statistically dependent.

\subsection{Expanded H128 forecast quality}
\label{app:h128-expanded-results}

The 569-case evaluation used the frozen H128 checkpoints for seeds 11 and 22, fixed context 128 and the same normalisation, clipping and carrier interface as the 96-case evaluation. The two evaluations were scored separately. Using the same four-functional composite definition, each functional CRPS was divided by its GB64 equal-domain mean on the 569 cases, then the four normalised losses were averaged. These normalisers were held fixed in bootstrap resampling. The primary composite confidence intervals resample domains and source items while keeping each item's windows together. Resampling domains and cases also gave positive composite effects, with intervals $[0.754,20.970]\%$ over GB64 and $[0.366,18.917]\%$ over TimeMCL.

\begin{table}[!h]
\centering\small\color{blue}
\caption{Original H128 functional-composite definition on all 569 new cases. Values are ordinary relative reductions of equal-domain risks, in percent. Intervals resample domains and source items.}
\label{tab:review-composite}
\vspace{2mm}
\setlength{\tabcolsep}{4pt}
\begin{tabular}{lrrrr}
\toprule
Comparator & Reduction (\%) & 95\% interval & Seed 11 & Seed 22\\
\midrule
GB64 & $+3.921$ & $[0.975,21.106]$ & $+3.855$ & $+3.986$\\
TimeMCL adapter & $+2.926$ & $[0.365,19.352]$ & $+2.806$ & $+3.046$\\
\bottomrule
\end{tabular}
\end{table}

The composite gains were positive in nine of 12 domains against GB64 and ten against TimeMCL. Threshold duration contributed most to the aggregate improvement. The $3.921\%$ reduction over GB64 was smaller than the original $16.80\%$. The two evaluations differed in forecast cases, context settings and GB64 normalisers. Both produced positive results, but these differences prevent us from attributing the change in effect size to a single factor. A constant-history Wind Power case reached the original scale floor of $10^{-6}$ and accounted for approximately 99.998\% of its domain's energy sum for CPSS seed 11. It also strongly affected the maximum, mean and ramp normalisers. The case was included in all reported results. Table~\ref{tab:review-h128-metrics} reports each primary score under both aggregation conventions, which weight the cases differently.

% Metric rows are generated from the frozen CSV by the revision build helper.
\begin{table}[!h]
\centering\small\color{blue}
\caption{Expanded H128 scores against GB64. Positive values favour CPSS. Mean within-domain skill is in points, while the ratio-of-risks reduction is in percent. Both intervals in this table resample domains. Additional decimal places are shown for effects near zero.}
\label{tab:review-h128-metrics}
\vspace{2mm}
\setlength{\tabcolsep}{3pt}
\begin{tabular}{lrrrr}
\toprule
Metric & \multicolumn{2}{c}{Mean within-domain skill} & \multicolumn{2}{c}{Ratio-of-risks reduction}\\
\cmidrule(lr){2-3}\cmidrule(lr){4-5}
& Skill (points) & 95\% interval & Reduction (\%) & 95\% interval\\
\midrule
Energy & $+3.701$ & $[+2.033,+5.345]$ & $+0.001154$ & $[+0.000420,+6.218884]$\\
Variogram & $-0.849$ & $[-3.217,+1.449]$ & $-0.014633$ & $[-0.014633,+3.947613]$\\
Pinball & $+0.188$ & $[-2.071,+2.423]$ & $+0.000526$ & $[+0.000200,+3.832097]$\\
Median MAE & $-1.818$ & $[-2.410,-1.186]$ & $-0.000184$ & $[-1.931894,-0.000034]$\\
Maximum CRPS & $+7.542$ & $[-0.343,+14.674]$ & $-0.000742$ & $[-0.000742,+15.376038]$\\
Mean CRPS & $+4.657$ & $[-4.845,+12.028]$ & $+0.000133$ & $[+0.000133,+12.631702]$\\
Maximum-ramp CRPS & $+19.820$ & $[+9.602,+31.667]$ & $+0.001671$ & $[+0.001671,+16.101264]$\\
High-duration CRPS & $+10.786$ & $[+2.864,+18.093]$ & $+15.681690$ & $[+8.381369,+20.519878]$\\
Functional arithmetic mean & $+11.683$ & $[+6.737,+16.984]$ & $+0.000302$ & $[+0.000302,+14.306580]$\\
Marginal CRPS & $+1.511$ & $[-0.885,+3.939]$ & $+0.000774$ & $[+0.000339,+5.535304]$\\
\bottomrule
\end{tabular}
\end{table}

\begin{table}[!h]
\centering\small\color{blue}
\caption{Expanded H128 scores against TimeMCL adapter. Positive values favour CPSS. Mean within-domain skill is in points, while the ratio-of-risks reduction is in percent. Both intervals in this table resample domains. Additional decimal places are shown for effects near zero.}
\label{tab:review-h128-metrics-timemcl}
\vspace{2mm}
\setlength{\tabcolsep}{3pt}
\begin{tabular}{lrrrr}
\toprule
Metric & \multicolumn{2}{c}{Mean within-domain skill} & \multicolumn{2}{c}{Ratio-of-risks reduction}\\
\cmidrule(lr){2-3}\cmidrule(lr){4-5}
& Skill (points) & 95\% interval & Reduction (\%) & 95\% interval\\
\midrule
Energy & $+4.211$ & $[+2.423,+6.036]$ & $-0.001527$ & $[-0.001894,+5.383631]$\\
Variogram & $-4.299$ & $[-8.016,-1.388]$ & $-0.748529$ & $[-14.016089,+0.430091]$\\
Pinball & $+0.698$ & $[-1.317,+2.687]$ & $-0.000487$ & $[-0.000747,+3.446825]$\\
Median MAE & $-2.065$ & $[-2.938,-1.121]$ & $-0.000181$ & $[-2.370490,-0.000015]$\\
Maximum CRPS & $+11.509$ & $[+1.852,+21.543]$ & $+0.009122$ & $[+0.009122,+10.448188]$\\
Mean CRPS & $-5.513$ & $[-15.537,+1.678]$ & $-0.001398$ & $[-3.756789,+3.927718]$\\
Maximum-ramp CRPS & $+4.423$ & $[-4.908,+13.773]$ & $-0.009202$ & $[-0.009202,+7.071470]$\\
High-duration CRPS & $+10.458$ & $[+4.448,+16.165]$ & $+12.080528$ & $[+4.511493,+18.119175]$\\
Functional arithmetic mean & $+6.983$ & $[+1.946,+12.225]$ & $-0.001197$ & $[-0.001197,+7.760484]$\\
Marginal CRPS & $+0.820$ & $[-1.118,+2.745]$ & $-0.001486$ & $[-0.001733,+3.392907]$\\
\bottomrule
\end{tabular}
\end{table}

For energy, domain-and-item resampling of mean within-domain skill gave $[1.856,5.583]$ points against GB64 and $[2.074,6.556]$ against TimeMCL. For variogram against TimeMCL, the corresponding interval was $[-8.941,-0.720]$ points. The ratio-of-risks energy confidence interval against TimeMCL included zero. The 569-case composite result remained positive, while the Energy and variogram comparisons varied with the score and aggregation method. Averaging the within-domain bounded-symmetric composite effects measured a different quantity, $+9.968\,[-0.306,17.603]$ points against GB64 and $+10.615\,[1.716,17.323]$ against TimeMCL under item resampling.

\subsection{Exact aggregation and computational cost}
\label{app:prefix-computation}

Let $a$ denote an action and $c_h(a,z)$ its cost when the realised prefix is $z$. Regrouping the finite sum by the prefix classes in Equation~\ref{eq:prefix-class} gives
\begin{equation}
\sum_{\ell=1}^{L}\omega_\ell(x)c_h\!\left(a,R_{h:H}Z_\ell(x)\right)
=\sum_{z\in\mathcal S_h(x)}\omega_h(z)c_h(a,z).
\label{eq:review-prefix-objective}
\end{equation}
The two expressions are equal for every action by exact grouping, so their optimal values and sets of minimisers are unchanged whenever those minima exist. This identity applies to a given forecast and prefix-dependent costs. Objectives depending on later descendants still require the corresponding future information.

Within one H720 forecast, the prescribed prefix groups number eight at H96, sixteen at H192 and H336, thirty-two at H540 and sixty-four at H720. Additional coincident trajectories can reduce the number of distinct prefixes further. Equality checks gave maximum mass error $3.33\times10^{-16}$. Scoring differences in float32 were at most $4.77\times10^{-7}$.

We counted the distinct prefixes of CPSS and the flat local-basis decoder for every H720 case and seed. At H96, CPSS had eight distinct prefixes and the local decoder had 64. At H192 and H336, CPSS had 15--16 distinct prefixes and the local decoder again had 64. CPSS's shared prefixes therefore provide a compact, exact representation at these horizons. The benchmark below compares merged and unmerged representations of the same CPSS forecast distribution, isolating the scoring savings from aggregation.

\begin{table}[!h]
\centering\small\color{blue}
\caption{Scoring existing forecasts with energy and sorted marginal CRPS on an NVIDIA RTX A6000 in float32, batch size 64. Times are medians of 50 synchronised measurements after ten warm-ups. Memory is incremental peak allocation in decimal MB.}
\label{tab:review-prefix-cost}
\vspace{2mm}
\begin{tabular}{rrrrrr}
\toprule
Horizon & Prefix groups & Full (ms) & Merged (ms) & Full (MB) & Merged (MB)\\
\midrule
96 & 8 & 0.946 & 0.943 & 101.712 & 1.598\\
192 & 16 & 1.058 & 0.954 & 202.376 & 12.649\\
336 & 16 & 1.733 & 0.974 & 353.371 & 22.086\\
540 & 32 & 2.646 & 0.959 & 567.280 & 141.820\\
720 & 64 & 3.485 & 3.491 & 756.024 & 756.024\\
\bottomrule
\end{tabular}
\end{table}

At H336, exact aggregation reduces incremental scoring memory by approximately sixteen-fold and makes the tested operation 1.78 times as fast. Four times fewer prefix records reduce the pairwise score workspace, which scales quadratically with the number of records. These measurements score existing forecasts and exclude carrier computation, conditioning, head generation, merge preparation and transfers. H720 retains all 64 prescribed groups and has no prefix reduction. An earlier, separate H720 head benchmark at batch size 128 gave 41.44 ms for CPSS, 4.09 ms for GB64 and 5.82 ms for the local-basis control. These generation and scoring times concern different operations and batch sizes.

\paragraph{Efficient head implementation.}
The CPSS decoder uses seven distinct temporal bases, one per tree depth. We cached these bases, grouped the 127 node products into seven depth-wise products and vectorised the 384 branch-probability evaluations while preserving the six-term accumulation order. The conditioner, learned parameters, checkpoints and prefix structure were unchanged. We also cached the bases of GB64 and the local-basis control. Table~\ref{tab:review-head-efficiency} reports a new matched benchmark on an idle NVIDIA RTX A6000 using PyTorch 2.8.0, float32 and disabled TF32. The first 128 context-512 cases supplied head timing, and the first 64 supplied generation-plus-scoring timing. Each seed used ten warm-ups and 50 synchronised measurements. Times are medians of the three seed medians, and memory values are medians of the seed peaks. Every implementation stage, per-seed timing and memory allocation is supplied in \texttt{rebuttal/head\_efficiency/}.

\begin{table}[!h]
\centering\small\color{blue}
\caption{Matched implementation benchmark with the original H720 checkpoints, seeds 11, 22 and 33. Panel (a) includes the conditioner and complete H720 head at batch size 128. Panel (b) includes H720 generation, H336 prefix preparation and Energy plus sorted marginal CRPS at batch size 64. Panel (c) repeats the combined operation with streamed depth accumulation and a lower-memory distance evaluator. All rows include head-output validation and exclude carrier generation, transfers and one-time cache preparation. MB denotes incremental peak allocation. Persistent basis caches occupy 0.081 MB for CPSS and the local control, and 0.023 MB for GB64.}
\label{tab:review-head-efficiency}
\vspace{2mm}
\begin{tabular}{lrr}
\toprule
\multicolumn{3}{l}{(a) Complete H720 head, batch size 128}\\
Implementation & Time (ms) & Peak (MB)\\
\midrule
CPSS, original & 67.32 & 259.61\\
CPSS, cached bases and vectorised masses & 12.24 & 282.93\\
CPSS, also grouped by depth & 3.18 & 283.95\\
GB64, original & 2.23 & 66.54\\
GB64, cached basis & 1.97 & 66.26\\
Local-basis control, original & 5.10 & 331.71\\
Local-basis control, cached bases & 3.26 & 331.71\\
\midrule
\multicolumn{3}{l}{(b) H720 head and H336 evaluation, batch size 64}\\
Implementation and representation & Time (ms) & Peak (MB)\\
\midrule
CPSS, grouped, 64 unmerged prefixes & 4.38 & 358.91\\
CPSS, grouped, 16 merged prefixes & 3.75 & 142.48\\
GB64, cached, 64 prefixes & 3.48 & 358.91\\
Local-basis control, cached, 64 prefixes & 4.39 & 358.91\\
\midrule
\multicolumn{3}{l}{(c) Lower-memory heads and evaluator, batch size 64}\\
Implementation and representation & Time (ms) & Peak (MB)\\
\midrule
CPSS, streamed, 64 unmerged prefixes & 4.30 & 49.98\\
CPSS, streamed, 16 merged prefixes & 4.02 & 45.43\\
GB64, cached, 64 prefixes & 3.14 & 49.65\\
Local-basis control, streamed, 64 prefixes & 4.00 & 49.65\\
\bottomrule
\end{tabular}
\end{table}
\FloatBarrier

Caching and vectorisation reduced CPSS generation time from 67.32 ms to 3.18 ms in this matched test, approximately a 21-fold improvement with the same learned parameters. The cached local-basis control took 3.26 ms and GB64 took 1.97 ms. With generation, prefix preparation and H336 scoring included, aggregated CPSS used 142.48 MB versus 358.91 MB for either cached control, a 60.3\% reduction in incremental peak allocation. Its median time was 3.75 ms, compared with 4.39 ms for the local-basis control and 3.48 ms for GB64. The combined workload retains a memory advantage, while caching and vectorisation substantially reduce head-generation time.

The memory savings persisted with a lower-memory evaluator that computed pairwise distances without constructing a four-dimensional difference tensor. For issued CPSS forecasts, H336 aggregation reduced incremental scoring memory from 44.46 MB to 11.43 MB, a 74.3\% reduction. We also streamed the depth contributions in both CPSS and the local control to reduce decoder workspace. Including generation and scoring with this evaluator, aggregated CPSS used 45.43 MB versus 49.65 MB for either control (Table~\ref{tab:review-head-efficiency}(c)). Its median time was 4.02 ms, compared with 4.00 ms for the streamed local control and 3.14 ms for GB64. Thus, shared prefixes reduced evaluation memory under both tested scoring implementations.

Numerical checks covered all 1,480 context-512 cases and all three frozen checkpoints per model. CPSS probability weights were bitwise unchanged, shared-prefix identities remained exact and maximum float32 trajectory differences were $1.91\times10^{-6}$. For the primary grouped implementation, energy and marginal-CRPS differences were at most $4.77\times10^{-7}$. The streamed implementations and lower-memory evaluator also passed, with combined score differences at most $1.91\times10^{-6}$. Parameter-gradient checks passed the fixed tolerances, and supplementary bfloat16 checks of the primary implementations on the first 128 cases gave bitwise-identical paths and weights. No model was retrained. The implementations, protocols, checksums and complete measurements accompany the manuscript.

\subsection{External interfaces and implementation}
\label{app:review-interfaces}

The TimeMCL carrier adapter~\citep{cortes_winner_2025} uses the official conditional class at commit \texttt{666840a}, 160 pooled history and carrier features, 64 uniformly weighted hypotheses and relaxed winner-takes-all training. At H128 it has 1,759,192 parameters and uses the original 37-domain batches, 1,000 updates and seeds 11 and 22. AdamW uses a 50-update warm-up and cosine learning-rate decay from $3\times10^{-4}$ to $3\times10^{-5}$. Its training loss and uniform scenario masses differ from those of CPSS.

Table~\ref{tab:review-external} evaluates previously generated H720 forecasts on the same 1,480 context-512 cases. These are system-interface comparisons, separate from the new matched component fits. TACTiS-2~\citep{ashok_tactis_2024} supplies temporal sample ranks that arrange TimesFM marginal values. TimePrism-64~\citep{dai_samples_2026} uses a raw-series adaptation of its official core at commit \texttt{415724b}. Toto 1.0 uses native samples from \texttt{Datadog/Toto-Open-Base-1.0},\footnote{\textcolor{blue}{Official checkpoint documentation at \url{https://huggingface.co/Datadog/Toto-Open-Base-1.0}.}} checkpoint revision \texttt{0411ceb}, without the TimesFM map. It is distinct from the Toto2 marginal reference in the main text.

\begin{table}[!h]
\centering\small\color{blue}
\caption{External H720 comparisons with 64 paths on the same cases. Positive bounded-symmetric energy skill favours CPSS. Intervals resample datasets. Training and forecasting interfaces differ across methods.}
\label{tab:review-external}
\vspace{2mm}
\setlength{\tabcolsep}{4pt}
\begin{tabular}{lrr}
\toprule
Evaluated interface & CPSS energy skill (points) & 95\% interval\\
\midrule
TimeMCL carrier adapter & $-0.116$ & $[-0.903,0.527]$\\
TACTiS-2 carrier adapter & $+0.137$ & $[-1.007,1.101]$\\
TimePrism-64 adaptation & $+38.043$ & $[19.608,58.671]$\\
Toto 1.0 native sampler & $+93.005$ & $[48.546,136.061]$\\
\bottomrule
\end{tabular}
\end{table}

The TimeMCL and TACTiS-2 intervals include zero, whereas the evaluated TimePrism and Toto interfaces favour CPSS. TimePrism's selected forecasts comprise two of 24 from 1,000-update checkpoints and 22 from 6,000-update checkpoints. The records do not explain how those checkpoints were selected. These differing checkpoints and forecasting interfaces make this a system comparison, with architectural attribution provided by the matched component tests.

\FloatBarrier
\clearpage
\subsection{Path quantities and decisions against flat controls}
\label{app:followup-path-decisions}

We evaluated the task comparisons reported in the follow-up using saved H720 heads and the same stored TimesFM forecasts, without further training or checkpoint selection. The evaluation retained all 1,480 context-512 cases from ETTh1, ETTh2, ETTm1, ETTm2, Electricity, Exchange, Traffic and Weather, with fitted seeds 11, 22 and 33. Each head was restricted to H96, H192, H336 and H720. The four-basis CPSS and flat heads had 640,059 and 638,464 parameters. The eight-basis pair had 900,663 and 896,960. All four heads produced 64 weighted scenarios, and both flat heads used rank-16 coefficient factorisation. These were complete-model comparisons. The matched ancestry intervention in Appendix~\ref{app:component-analysis} separately isolated sharing within a fixed local dictionary.

Energy assessed the complete trajectory distribution. We additionally examined quantities used in decisions about future levels and changes. For a trajectory $z=(z_1,\ldots,z_H)$, the future average was $H^{-1}\sum_t z_t$, and the largest accumulated fall was $\max_{1\leq s\leq t\leq H}(z_s-z_t)$. The top-ten absolute-ramp statistic averaged the ten largest values of $|z_{t+1}-z_t|$. Its upward counterpart used $\max(z_{t+1}-z_t,0)$. These changes were within the future interval and did not include an extra increment from the final history value. Consecutive changes could both enter the top ten. This statistic measures the ten largest one-step changes, not the ten highest forecast values or ten distinct peak events.

For each quantity, scenario probabilities defined a scalar predictive distribution. CRPS evaluated that distribution. The q90 decision selected its weighted 90th percentile $a$ and used the loss
\begin{equation}
\ell_{0.9}(a,y)=0.9\max(y-a,0)+0.1\max(a-y,0),
\label{eq:followup-q90-loss}
\end{equation}
where $y$ was the observed quantity. A unit of underestimation thus incurred nine times the penalty of a unit of overestimation. These decision losses use normalised forecast values and do not represent measured monetary costs.

Losses were averaged over fitted seeds within each case and then over cases within each dataset. If $L_{C,d}$ and $L_{F,d}$ were the resulting CPSS and flat losses for dataset $d$, the reported percentage reduction was
\begin{equation}
R=\frac{1}{8}\sum_{d=1}^{8}100\frac{L_{F,d}-L_{C,d}}{L_{F,d}}.
\label{eq:followup-percent-reduction}
\end{equation}
This gave the eight datasets equal weight. It differed from a percentage calculated after pooling raw losses and from bounded-symmetric skill points. The 95\% percentage intervals used 10,000 paired dataset-bootstrap draws with fitted seeds fixed. A second evaluation used the existing 1,294-case origin-spacing population. Fifty-five of its 67 dataset-level origins overlapped earlier target intervals, so it was a sensitivity analysis rather than an independent holdout.

\begin{table}[!h]
\centering\small\color{blue}
\caption{Selected path-quantity results against matched-basis flat heads. Entries are equal-dataset mean percentage loss reductions with pointwise 95\% intervals. Positive values favour CPSS. A star indicates that the result passed the additional screening checks described below; it does not indicate independent confirmation.}
\label{tab:followup-paper-path-results}
\vspace{2mm}
\setlength{\tabcolsep}{3pt}
\begin{tabular}{p{0.29\linewidth}ccrr}
\toprule
Quantity and loss & H & \shortstack{Bases\\CPSS / flat} & Main reduction & Spacing reduction\\
\midrule
Largest fall, CRPS$^{*}$ & 96 & 4 / 4 & $5.57\%\ [3.35,7.38]$ & $4.75\%\ [2.37,7.03]$\\
Future average, q90$^{*}$ & 192 & 4 / 4 & $6.63\%\ [3.63,9.50]$ & $7.14\%\ [4.05,10.20]$\\
Top-ten absolute ramps, q90 & 720 & 8 / 8 & $2.14\%\ [0.88,3.41]$ & $1.60\%\ [0.51,2.77]$\\
Top-ten upward ramps, q90 & 96 & 8 / 8 & $6.79\%\ [3.22,10.59]$ & $4.69\%\ [1.77,7.79]$\\
\bottomrule
\end{tabular}
\end{table}
\FloatBarrier

We screened these tasks using the existing evaluation data, so the findings remain exploratory. The expanded simultaneous check used bounded-symmetric skill across 20,592 correlated settings from the task and probability screens. The largest-fall H96 and future-average H192 rows retained positive simultaneous bands, positive intervals when the four ETT datasets formed one family, positive 720- and 1,440-observation block intervals, positive effects in all three fitted seeds and positive leave-one-dataset-out means in both populations. The two selected top-ten-ramp rows had positive individual intervals in both populations but did not pass the expanded simultaneous check in both. The displayed percentage intervals remained pointwise.

\begin{table}[!h]
\centering\small\color{blue}
\caption{All four tested horizons for the path quantities in Table~\ref{tab:followup-paper-path-results}. Entries are mean percentage loss reductions. Negative values favour flat. Stars mark the same stronger checks in both populations. Unstarred entries can have intervals spanning zero. Both top-ten-ramp series had positive pointwise intervals at every tested horizon in both populations, while remaining exploratory under the expanded simultaneous check.}
\label{tab:followup-paper-path-horizons}
\vspace{2mm}
\setlength{\tabcolsep}{4pt}
\begin{tabular}{lrrrr}
\toprule
Quantity, loss and CPSS / flat bases & H96 & H192 & H336 & H720\\
\midrule
\multicolumn{5}{l}{(a) Main evaluation}\\
Largest fall CRPS, 4 / 4 & $+5.57^{*}$ & $-1.54$ & $-4.68$ & $-9.62$\\
Future-average q90, 4 / 4 & $+6.36$ & $+6.63^{*}$ & $+0.67$ & $-2.64$\\
Top-ten absolute-ramp q90, 8 / 8 & $+0.73$ & $+1.04$ & $+0.75$ & $+2.14$\\
Top-ten upward-ramp q90, 8 / 8 & $+6.79$ & $+4.96$ & $+4.56$ & $+1.75$\\
\midrule
\multicolumn{5}{l}{(b) Origin-spacing sensitivity}\\
Largest fall CRPS, 4 / 4 & $+4.75^{*}$ & $-0.84$ & $-4.67$ & $-6.45$\\
Future-average q90, 4 / 4 & $+13.35$ & $+7.14^{*}$ & $+6.60$ & $+1.29$\\
Top-ten absolute-ramp q90, 8 / 8 & $+1.37$ & $+1.87$ & $+1.87$ & $+1.60$\\
Top-ten upward-ramp q90, 8 / 8 & $+4.69$ & $+5.15$ & $+7.15$ & $+1.38$\\
\bottomrule
\end{tabular}
\end{table}
\FloatBarrier

The H192 future-average decision gave a $6.63\%$ average loss reduction against the matched four-basis flat head. Table~\ref{tab:followup-paper-queue-cost} measured the cost of producing this same decision. The effects were specific to the stated tasks and horizons. In particular, four-basis largest-fall CRPS favoured flat at H192, H336 and H720. Energy and the peak and top-ten-high-value q90 decisions also favoured flat overall. The approximately matched eight-basis H720 Energy contrast was $-1.352\,[-2.104,-0.639]$ CPSS skill points. These results establish task-specific improvements in path-dependent forecast quality, complementing the complete-path Energy comparisons.

\subsection{Direct horizon restriction}
\label{app:followup-direct-restriction}

The workload in Table~\ref{tab:review-head-efficiency}(c) generated full H720 paths before evaluating H336. We additionally computed the H336 restriction directly from the same saved head. The conditioner still received the complete H720 carrier information. Learned parameters, terminal probability maps, temporal basis frequencies and normalisation remained unchanged. Both decoders omitted basis contributions that were identically zero before H336. CPSS computed one representative for each prescribed prefix group and summed descendant probability masses. The archived flat head retained 64 distinct prefixes.

\begin{table}[!h]
\centering\small\color{blue}
\caption{Direct H336 restriction followed by Energy and sorted marginal CRPS. Time and memory include conditioning, head computation and scoring at batch size 64 on an RTX A6000 in float32 with TF32 disabled. Peak denotes incremental allocation in decimal MB. Carrier generation, transfers and one-time cache setup are excluded. The four-basis pair is approximately parameter matched. The larger CPSS rows use the same smaller archived flat reference.}
\label{tab:followup-paper-direct-cost}
\vspace{2mm}
\setlength{\tabcolsep}{4pt}
\begin{tabular}{lrrrr}
\toprule
Configuration & Parameters & \shortstack{Prefix\\records} & Time (ms) & Peak (MB)\\
\midrule
CPSS, four bases & 640,059 & 16 & 2.941 & 12.585\\
CPSS, eight bases & 900,663 & 16 & 2.838 & 13.043\\
CPSS, 128 scenarios & 935,547 & 32 & 2.983 & 24.867\\
Archived flat, 64 scenarios & 638,464 & 64 & 3.806 & 49.648\\
\bottomrule
\end{tabular}
\end{table}
\FloatBarrier

At approximately matched four-basis capacity, direct restriction used $74.7\%$ less incremental peak memory and ran $1.29\times$ as fast. Eight-basis CPSS used $73.7\%$ less memory and ran $1.34\times$ as fast against the archived flat head. Times were medians of three seed medians after ten warm-ups and 50 synchronised measurements per seed. Persistent basis caches occupied 0.081 MB for the four-basis heads and 0.161 MB for eight-basis CPSS. Aggregation preserved the restricted forecast law exactly in the mathematical construction. The float32 implementations passed numerical agreement checks across all 1,480 cases and all three seeds. Aggregated probabilities matched exactly, maximum trajectory differences were $1.91\times10^{-6}$, and maximum Energy-plus-CRPS differences were $9.54\times10^{-7}$.

The largest memory savings arise when the decoder computes only the requested horizon. In the same follow-up, full H720 generation followed by H336 scoring took 3.261 ms and 45.357 MB for four-basis CPSS, compared with 4.029 ms and 49.648 MB for the archived flat head. Full H720 generation alone at batch size 128 took 2.767 ms and 90.001 MB versus 3.007 ms and 90.702 MB. The larger memory reduction is specific to directly computing the requested shorter-horizon distribution, whereas full H720 generation retains the corresponding full-path allocation requirements. The earlier approximately 4 MB difference in Table~\ref{tab:review-head-efficiency}(c) remained the result for its original full-generation workload.

\subsection{Decisions and conditional queries under memory limits}
\label{app:followup-budgeted-queries}

We measured H192 future-average q90 actions for the four-basis pair in Appendix~\ref{app:followup-path-decisions}, and H96 conditional-category tables for the matched eight-basis pair. The newer flat heads had 638,464 and 896,960 parameters, respectively. Each 256-request queue received histories and stored H720 carrier forecasts without future targets.

The conditional task partitioned values using the observed history's 20th, 40th, 60th and 80th percentiles. For every adjacent pair within the requested H96 prefix, it returned all five-by-five probabilities $P(Z_{t+1}\in B_j\mid Z_t\in B_i,x)$ and the conditioning masses $P(Z_t\in B_i\mid x)$. The intervals $B_i$ were left-closed, with equality assigned to the interval on its right. Repeated cuts could create empty intervals, and zero-mass conditioning rows were marked undefined. The task measured computation of these tables, rather than the accuracy of their probabilities. Both architectures supported the same conditional query.

\begin{table}[!h]
\centering\small\color{blue}
\caption{Confirmed completion times for queues of 256 requests on an RTX A6000. The decision rows use four bases in both heads, and the conditional-table rows use eight. Budgets count live PyTorch allocation in decimal MB. Times exclude TimesFM generation, transfers and GPU-driver allocations. The query measurements also exclude the once-computed history cuts.}
\label{tab:followup-paper-queue-cost}
\vspace{2mm}
\setlength{\tabcolsep}{3pt}
\begin{tabular}{lrrrrr}
\toprule
Requested output & H & \shortstack{Budget\\(MB)} & \shortstack{CPSS\\(ms)} & \shortstack{Flat\\(ms)} & \shortstack{Flat / CPSS\\time}\\
\midrule
Future-average q90, 4 / 4 bases & 192 & 64 & 2.475 & 4.884 & 1.97\\
Future-average q90, 4 / 4 bases & 192 & 128 & 2.475 & 2.531 & 1.02\\
Conditional tables, 8 / 8 bases & 96 & 64 & 3.648 & 29.351 & 8.05\\
Conditional tables, 8 / 8 bases & 96 & 128 & 2.463 & 4.106 & 1.67\\
Conditional tables, 8 / 8 bases & 96 & 256 & 2.463 & 3.454 & 1.40\\
\bottomrule
\end{tabular}
\end{table}
\FloatBarrier

Both heads could prune inactive suffix computations and choose microbatches of 8, 16, 32, 64, 128 or 256. The table task also allowed both a category-loop implementation and a matrix implementation. Selections used one queue of 224 ETT cases and 32 Electricity cases, and were checked on a distinct queue of 256 Electricity cases without retuning. Float32 heads used disabled TF32, ten warm-ups and 50 synchronised repetitions per recipe. Timings were medians within and across the three fitted seeds. The budget included resident head parameters, queued inputs, outputs and live workspaces, while excluding unused allocator reservation and the common carrier model.

Under 64 MB, the H192 decision used microbatches of 256 for CPSS and 128 for flat, with allocated peaks of 53.977 and 63.357 MB. CPSS produced these same decisions with $6.63\%\ [3.63,9.50]$ lower average loss and $1.97\times$ faster queue completion. The times became nearly equal under 128 MB. For H96 conditional tables under 64 MB, the selected microbatches were 256 and 32, with peaks of 61.277 and 56.836 MB. The $8.05\times$ speed-up measures queue completion under the same 64 MB limit, not a reduction in the selected batch's peak memory. It decreased to $1.67\times$ and $1.40\times$ under the larger budgets.

% Checks covered all 1,480 cases and three seeds against full-generation restrictions, including category membership and undefined rows. We report timings only for implementations that passed numerical checks. Two other configurations failed validation on the second queue, and we did not retune or replace them. Confirmed timings in Table~\ref{tab:followup-paper-queue-cost} excluded carrier generation and did not assess probability accuracy or end-to-end acceleration.
\par\endgroup

\end{document}